%% file: main.tex
\documentclass{article}
\usepackage{microtype,graphicx,subcaption,booktabs}
\usepackage[hyperfootnotes=false]{hyperref}

\usepackage[preprint]{icml2027}
\usepackage{amsmath,amssymb,mathtools,amsthm}
\usepackage{xurl}
\usepackage{pgfplots}
\pgfplotsset{compat=1.18}

\definecolor{muoncol}{HTML}{475569}
\definecolor{epslow}{HTML}{1D4ED8}
\definecolor{epsmid}{HTML}{087F72}
\definecolor{epshigh}{HTML}{A34B16}
\newcommand{\fro}[1]{\lVert #1\rVert_F}
\newcommand{\inner}[2]{\langle #1,#2\rangle_F}
\newcommand{\sym}{\operatorname{sym}}
\newcommand{\pol}{\operatorname{polar}}
\newtheorem{theorem}{Theorem}
\newtheorem{corollary}{Corollary}[theorem]
\newtheorem{proposition}{Proposition}
\theoremstyle{definition}
\newtheorem{definition}{Definition}
\input{yho_design_space.tex}
\icmltitlerunning{The Nature of Optimization in Deep Learning}
\begin{document}
\twocolumn[
\icmltitle{The Nature of Optimization in Deep Learning}
\begin{icmlauthorlist}
\icmlauthor{Yiheng Zhang}{}\qquad
\icmlauthor{Kaiyan Zhao}{}\qquad
\icmlauthor{Yiming Wang}{}\qquad
\icmlauthor{Leong Hou U}{}
\end{icmlauthorlist}
\icmlcorrespondingauthor{Yiheng Zhang}{\href{mailto:yiheng.zhang@connect.um.edu.mo}{yiheng.zhang@connect.um.edu.mo}}
\icmlkeywords{Deep learning, optimization, training dynamics, matrix optimization}
\vskip 0.3in
]
\hypersetup{pdfsubject={Preprint on deep learning optimization},pdfauthor={Yiheng Zhang, Kaiyan Zhao, Yiming Wang, Leong Hou U}}
\printAffiliationsAndNotice{\href{https://osds-research.github.io/}{Project website}\enspace\textperiodcentered\enspace\href{https://github.com/YihengZhang-dwbh/Fast-YHO}{Fast YHO code}}
\begin{abstract}
Late in training, gradients can remain large as loss levels off far above zero. An optimizer that seems to oscillate around a sharp minimum may still have a long descent ahead. We call this the \emph{illusion of a sharp minimum}. Large movements can dominate each step yet cancel in the cancellation subspace (CS), leaving small displacements in the persistence subspace (PS) to account for long-run progress. We propose \emph{Dynamical Self-Selection} (DSS) to explain how this structure arises. Steep, persistent descents tend to run out first when followed closely. Overshoots regenerate strong opposing gradients, while weak signals given little travel can still offer substantial gains. The very success of early optimization can thus make signal strength an increasingly unreliable guide to where the greatest gains remain. On a plateau in a 64-layer linear network, we identify a direction using only past gradients. A single step of the original length along this fixed direction lowers loss from every one of the next 500 states on the original trajectory. We believe that the essence of deep learning optimization is to follow faint, persistent signals amid strong oscillations down a path to a global minimum that remains even when loss appears to have bottomed out. Steps must be allocated before persistence becomes evident. At fixed step length, \emph{Output-Space Descent Shaping} (OSDS) maximizes the minimum share of a reference decrease predicted across identifiable layer-output directions. This principle explains exact Muon's multi-step advantage in specific valleys and yields a new optimizer, YHO.
\end{abstract}

\begin{figure*}[t]\centering
\includegraphics[width=\linewidth]{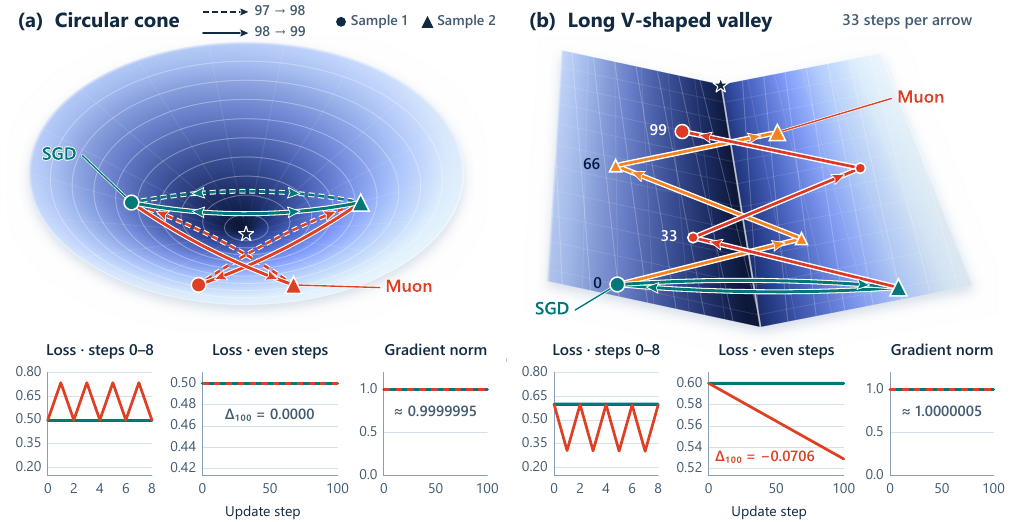}
\caption{Cone and valley. (a) A sharp conical minimum. (b) A long V-shaped valley. Normalized SGD and exact Muon share the start and step length and use no momentum. Circles and triangles mark two sample outputs of one linear layer, scaled by \(\sqrt{2}\). Stars mark global minima. Arrows show successive steps on the left and displacements over 33 steps on the right. Below are loss at successive and even steps and the raw gradient norm. Alternating colors indicate overlap. \(\Delta_{100}\) is Muon loss minus SGD loss at step 100.}
\label{fig:valley}
\end{figure*}

\section{Introduction}
\label{sec:intro}
The difficulty of training deep networks has long been attributed to the many poor local minima that highly nonconvex losses may admit. Such minima exist in some two-layer networks even for realizable targets~\citep{safran2018}. Yet in a high-dimensional random landscape model, minima well above the optimum become exponentially rarer with size~\citep{choromanska2015}. Another influential account points to flat regions around numerous high-dimensional saddles~\citep{dauphin2014saddle}, prompting work on how to escape them faster~\citep{jin2017escape}.

How much do these local obstacles impede global optimization? In certain deep linear networks, every local minimum is global~\citep{kawaguchi2016,laurent2018linear}. Some sufficiently wide nonlinear networks even admit a continuous path from any start to arbitrarily near the optimal loss without ever increasing it~\citep{nguyen2019}. Under other conditions, gradient descent itself converges geometrically to a global optimum~\citep{oymak2019}.

Despite this progress, what makes deep learning optimization difficult remains unsettled. The results above rest on different assumptions and can all hold at once. Establishing that an obstacle exists tells us little about whether it accounts for a particular stall. Given a plateau in training, we still need observations that can test one explanation while ruling out another on that very run.

Different diagnoses should also lead to different optimizer designs. The saddle hypothesis directly inspired methods for escaping saddles~\citep{dauphin2014saddle}. Yet successful rules, from Adam's moment estimates~\citep{kingma2014adam} to Muon's approximate polar factors~\citep{jordan2024muon}, rarely follow directly from these accounts. Designing and selecting updates still relies heavily on intuition, engineering experience and experimentation. We seek an explanation testable in training that can guide optimizer design before those experiments.

We propose a different explanation for what makes deep learning optimization difficult. Late in training, gradients can remain large while consecutive updates point in nearly opposite directions and loss levels off far above zero. An optimizer that seems to oscillate around a sharp minimum may still face a long downhill path. We call this the \emph{illusion of a sharp minimum}.

Figure~\ref{fig:valley} shows how the illusion arises. We construct two very different landscapes, a cone rising steeply on all sides and a long V-shaped valley. Surprisingly, from the same start with the same step length, normalized SGD produces almost equally flat loss curves, nearly identical gradient norms and even successive gradients nearly \(180^\circ\) apart in both. From these observations alone it is hard to tell which landscape we occupy.

The difference lies in what survives each round trip. On the cone, the return step cancels both components. In the valley, too, a discrete step can cross the floor and elicit a strong opposing gradient that sends the optimizer back. The two large steps across the valley cancel, but the two small steps along it add up. We call this coexistence of a \emph{cancellation subspace} (CS) and a \emph{persistence subspace} (PS) the \emph{CS--PS structure}. The displacement left after each round trip is almost negligible, yet it accounts for all progress down the valley.

Can we find a persistent descent hidden in such oscillations in a deep network? We study a 64-layer linear network that can fit its target exactly. By the deep linear result above, every local minimum has zero loss. Full-batch normalized SGD initially reduces loss rapidly before leveling off far above zero. Summing the decreases predicted by each step's starting gradient and actual update exceeds the starting loss in just four steps. Yet loss falls only \(1.3\%\) over 500 steps. Using only earlier gradients, we select and freeze a direction. From each of the 500 original states we separately take one step of the original length along it. Every trial lowers loss. As in the long valley, strong oscillations on this apparent plateau conceal a persistent descent.

Why would an optimizer that initially makes rapid progress come to spend most of each step going back and forth? We propose the \emph{Dynamical Self-Selection} (DSS) hypothesis. Strong, persistent signals given ample travel tend to exhaust their gains first. After all, had the dominant signals in the chain kept delivering the predicted decreases, loss would have reached zero long ago. Steep walls can regenerate strong gradients of opposite sign after every overshoot. A gentle slope may still have a long way to go precisely because its weak signal has received so little of each step.

This yields a testable prediction. Along a persistent descent that gradually flattens, allocating more travel earlier should leave less to gain later in the same direction. We varied the allocation to a preselected direction in the chain. In all 16 pairs, the branch that traveled farther along it later achieved a smaller average best one-step decrease along it under the same budget. Gradients guide each step, and how we allocate each step helps select which opportunities remain. The strongest signals today can thus diverge from the directions most worth pursuing.

\emph{We believe that in typical deep network training, even when loss appears to have bottomed out, a downhill path to a global minimum still lies underfoot. Strong oscillations in the CS often dominate each step, yet faint signals in the PS guide us the whole way. Following the latter amid the former is the essence of deep learning optimization.}

As signal strength and remaining gains diverge, allocating by strength can spend too much of each step in the CS, creating the Valley Dilemma~\citep{zhang2025hvadam}. Raising the learning rate can amplify oscillations. Lowering it can damp them but also shorten the next advance along the floor. The steepest direction may limit step length while the gentlest sets the time to arrival. Return to Figure~\ref{fig:valley} and replace normalized SGD with exact Muon at the same step length. The two landscapes now yield strikingly different dynamics. Muon still retraces its steps on the cone but advances rapidly toward the distant minimum in the valley.

Muon gains ground by giving more of each step to the weak signal along the floor. In deep networks, however, valleys can bend and once fruitful directions can run dry. Persistence takes many steps to verify, but we must allocate the current step now. Missing one weak direction could mean missing the only remaining descent. We therefore seek to preserve descent on every direction that could carry a persistent signal. A linear layer's weights affect data loss through the sample outputs. We accordingly study how each step distributes descent in layer-output space and call this design principle \emph{Output-Space Descent Shaping} (OSDS).

\noindent\textbf{Contributions.}
\begin{itemize}
\item \textbf{CS--PS Structure and Dynamical Self-Selection.} We propose this structure and the DSS hypothesis to explain the illusion of a sharp minimum and why signal strength and remaining gains can systematically diverge. We prove arbitrarily slow descent at fixed gradient norm and step length in a convex valley without stationary points. We also discover a hidden persistent descent on a 64-layer network's plateau.
\item \textbf{Output-Space Descent Shaping.} We prove that for a nonzero gradient, only steepest descent gives a nonnegative first-order decrease along every weight direction. Averaging sample contributions along each output axis preserves the total predicted decrease of a given step. We show that a step can then depart from steepest descent and still predict descent along every identifiable output axis. To distinguish a gentle slope from a short step, we use the predicted decrease for equal output travel as a reference. At fixed weight step length, OSDS maximizes the smallest fraction of this reference across identifiable axes. We derive the unique solution for a positive definite input metric.
\item \textbf{From explaining an optimizer to deriving one.} With this reference, isotropic inputs and the current gradient give exact Muon. This explains its multi-step advantage in specific valleys and predicts that in our V-shaped valley, the gentler the floor, the larger its two-step loss reduction relative to normalized SGD. General input metrics yield YHO and its fast approximation, Fast YHO.
\end{itemize}

\section{Preliminaries}
\label{sec:preliminaries}

\textbf{Step length and predicted decrease.}
Consider a linear layer with weights \(W\in\mathbb R^{m\times n}\) and gradient \(G\). Write the update as \(W\gets W-\eta U\), with \(\fro{U}=1\). At fixed shape, matching the step length \(\eta\) matches the update RMS \(\eta/\sqrt{mn}\). The gradient at the start of the step predicts a loss decrease of \(\eta\inner{G}{U}\). The actual decrease also depends on how the slope changes along the step.

\textbf{Two allocations of the same step.}
For a nonzero gradient with compact SVD \(G=PSQ^\top\) and rank \(r\), we compare
\[
 U_{\rm SGD}=\frac{G}{\fro{G}},\qquad
 U_{\rm M}=\frac{PQ^\top}{\sqrt r}.
\]
Normalized SGD assigns lengths proportional to the singular values. Exact Muon assigns equal lengths to the active singular directions~\citep{jordan2024muon}. Here both use the current gradient without momentum.

\textbf{From weights to outputs.}
Fix inputs \(X=[x_1,\ldots,x_N]\) and the downstream computation. If \(W\) enters the data loss only through \(WX\), the output change \(-\eta UX\) determines the loss change. For sample output gradients \(g_i\), the gradient of the mean loss is \(G=N^{-1}\sum_i g_i x_i^\top\).

\section{Two Landscapes, One Apparent Plateau}
\label{sec:valley}\label{sec:valley-loss-rate}
With one input any nonzero gradient has rank one, so both rules agree. In Figure~\ref{fig:valley} two inputs \(e_1,e_2\) share a \(2\times2\) matrix. Write \(p_\pm=(e_1\pm e_2)/\sqrt2\) and \(W=x e_1p_-^\top+z e_2p_+^\top\). The scaled outputs \(\sqrt2 We_i=(\pm x,z)^\top\) have equal losses. The two landscapes give mean losses
\[
 L_C=\frac{\sqrt{x^2+(z+ba)^2}}q,\quad L_V=|x|+b|z+D|.
\]
Set \(0<b<1\), \(q=\sqrt{1+b^2}\), \(a=\eta/(2q)\). Start at \((a,0)\). Figure~\ref{fig:valley} uses \(b=.001,\eta=1,D=100\).

\begin{proposition}[What survives a round trip]\label{prop:valley-loss-rate}
For either rule the first step is identical across landscapes. On the cone both rules return after two steps. In the valley, over any two steps before reaching the end \(z=-D\), normalized SGD lowers loss by \(2\eta b^2/q\) and exact Muon by \(\sqrt2\eta b\).
\end{proposition}

The gradient norms are \(1/q\) and \(q\), respectively. Successive SGD gradients have cosines \(-1\) and \((b^2-1)/q^2\). As \(b\) shrinks, the norms and angles converge and both loss traces flatten, even if \(bD\) stays large. Yet Muon's two-step advantage in the valley grows as \(q/(\sqrt2 b)\). Wall crossings cancel in the CS. Advances in the PS accumulate in steps of length \(\eta b/q\) or \(\eta/\sqrt2\). These roles can change across windows.

Even without stationary points, normalized SGD can descend arbitrarily slowly. In \(L=\kappa x^2/2+bz\), a transverse cycle keeps \(\|\nabla L\|=\eta\kappa/2\) while loss falls by only \(2b^2/\kappa\) per step. Appendix~\ref{app:toy-properties} proves both results and gives a valley where the downhill direction lies between rotating singular axes. There too Muon gains more per round trip.

\section{Output-Space Descent Shaping}
\label{sec:signed}
\subsection{What Does a Weight Step Deliver to Each Output Direction?}
\label{sec:geometry}

In the long valley we know to redirect motion from the CS to the PS. In deep networks the directions in each can change. As valleys bend or gains run out, components that once accumulated may cancel, while others that cancelled may persist. Even in a simple valley, a persistent direction can lie between rotating singular axes (Proposition~\ref{prop:oblique-valley}).

Persistence takes many steps to establish, yet we must allocate each step now. Missing one direction could cost us the only sustained descent left. Can we reallocate the step while keeping the predicted decrease nonnegative along every weight direction?

\begin{proposition}[Rigidity in weight space]\label{prop:rigidity}
Let \(g=\operatorname{vec}(G)\ne0\) and \(u=\operatorname{vec}(U)\). The predicted decrease per unit step along a unit weight axis \(v\), \((v^\top g)(v^\top u)\), is nonnegative for every \(v\) if and only if \(u=cg\) for some \(c\ge0\).
\end{proposition}
\begin{proof}
Nonnegative multiples suffice. Otherwise normalize \(g,u\) to distinct unit vectors \(a,b\). Along \(v=(a-b)/\|a-b\|_2\), we have \(v^\top a>0>v^\top b\).
\end{proof}

At fixed length this forces us back to normalized SGD, the allocation we sought to change. No rotation can help since we protect every weight direction.

Does this rigidity extend to layer outputs? Suppose \(W\) affects data loss only through \(WX\). With inputs and the rest of the network fixed, updates yielding identical layer outputs give identical losses. We can keep the step budget in weight space and assess descent along each output axis by pooling its contributions across samples.

Along a unit output axis \(h\), the RMS motion per unit step is
\begin{equation}
\frac{\|h^\top UX\|_2}{\sqrt N}=(h^\top U\Sigma_xU^\top h)^{1/2}.
\label{eq:featuremotion}
\end{equation}
Here \(\Sigma_x=XX^\top/N\). At fixed weight step length \(\eta\), the inputs that form \(G\) also set the scale of motion. Its RMS can vary across updates up to \(\eta\sqrt{\lambda_{\max}(\Sigma_x)}\). Reversing \(U\) preserves this RMS but reverses the sign of the predicted decrease. We therefore pair each sample's motion with its slope along \(h\) and average.
\begin{equation}
D_h(U)=N^{-1}\sum_i(h^\top g_i)(h^\top Ux_i)=h^\top UG^\top h .
\label{eq:axisdecrease}
\end{equation}
Summing \(D_h\) over any orthonormal output basis recovers the full predicted decrease per unit step, \(\inner{G}{U}\). We now require a nonnegative average contribution across samples on each output axis. This holds for all \(h\) exactly when \(\sym(UG^\top)\succeq0\), where \(\sym(A)=(A+A^\top)/2\).

Even at fixed total predicted decrease, allocations can differ. For \(G=I_2\), consider
\[
 U_1=\begin{pmatrix}1&0\\0&0\end{pmatrix},\qquad
 U_2=\tfrac12\begin{pmatrix}1&1\\-1&1\end{pmatrix}.
\]
Both have gradient cosine \(\alpha=\inner{G}{U}/(\fro{G}\fro{U})=1/\sqrt2\). Yet \(D_{e_2}(U_1)=0\), whereas \(U_2\) gives \(D_h(U_2)=1/2\) on every unit axis. If only the second axis persists, \(U_1\) misses it entirely. The step \(U_2\), oblique to \(G\), shows what pooling across samples makes possible.

\emph{Two goals incompatible in weight space can thus coexist at the layer output. We can depart from steepest descent and still secure a positive first-order decrease along every identifiable output axis} \(h\) (\(G^\top h\ne0\)).

\subsection{A Shared Descent Template}
\label{sec:shared-reference}
Under DSS even a weak signal can point down a long slope. If we can protect every identifiable axis while reallocating the step, how much descent should each receive? To separate slope from step length, we first compare equal output displacements.

We measure displacement with \(\Sigma\succ0\), using \(\Sigma_x\) if invertible or, for input dimension \(n\) and \(0<\epsilon\le1\),
\[
  \Sigma\propto(1-\epsilon)\Sigma_x/\fro{\Sigma_x}+\epsilon I_n/\sqrt n .
\]
On axis \(h\), the largest \(D_h(V)\) under \(h^\top V\Sigma V^\top h\le1\) is \(\sqrt{h^\top C h}\), where \(C=G\Sigma^{-1}G^\top\).

Using these maxima lets each axis choose its own step, yet the optimizer takes just one. In the rank-one example of Appendix~\ref{app:axiswise-ceiling}, even a full step along the sole signal mode has vanishing projection as an axis turns perpendicular to it. The benchmark assumes unit motion, so the fraction attained tends to zero. No step here guarantees a uniformly positive fraction.

We therefore derive all benchmarks from one update. Combining single-axis optima on any orthonormal basis of the signal space gives unit motion along each basis axis. For unit motion in every direction in this space, these displacements must be mutually \(\Sigma\)-orthogonal. Choosing an eigenbasis of \(C\) eliminates the cross terms (Appendix~\ref{app:assemble-vzero}), giving a shared reference \(V_0\) with
\[
V_0\Sigma V_0^\top=P_{\operatorname{range}(G)} .
\]
The right side projects onto the signal space. The weight budget applies to the update we score against this reference. For signal strength \(\sigma>0\), a scale \(\delta\ge0\) allows a reference displacement of \(\sigma/\sqrt{\sigma^2+\delta^2}\), giving
\begin{equation}
\begin{aligned}
V_\delta&=(C+\delta^2 I)^{-1/2}G\Sigma^{-1},\\
D_h(V_\delta)&=h^\top T_\delta h,\\
T_\delta&=V_\delta G^\top
=\begin{cases}
C(C+\delta^2 I)^{-1/2},&\delta>0,\\
C^{1/2},&\delta=0.
\end{cases}
\end{aligned}
\label{eq:shared-reference-matrix}
\end{equation}
At zero scale, the inverse acts on the signal support. In general, assigning positive reference displacement \(\phi(\sigma_j)\) to each orthonormal signal eigenvector \(q_j\) of \(C\), with eigenvalue \(\sigma_j^2\), defines the template \(T_\phi=\sum_{\sigma_j>0}\sigma_j\phi(\sigma_j)q_jq_j^\top\). Its quadratic form covers oblique axes as well. Equation~\eqref{eq:shared-reference-matrix} uses \(\phi(\sigma)=\sigma/\sqrt{\sigma^2+\delta^2}\) (Appendix~\ref{app:signed-reference}).

\begin{definition}[Relative descent floor]\label{def:zyh}
Let \(U,G\in\mathbb R^{m\times n}\) be a proposed update direction and the current gradient. Given \(\Sigma\succ0\) and a shared descent template \(T_\phi\), set \(Z_{\mathrm{YH},\phi}=0\) if \(G=0\) or any \(D_h(U)<0\). Otherwise define
\begin{equation}
Z_{\mathrm{YH},\phi}(U;G,\Sigma)=
\displaystyle\inf_{\substack{\|h\|_2=1\\G^\top h\ne0}}
\frac{h^\top UG^\top h}{h^\top T_\phi h}.
\label{eq:zyh}
\end{equation}
\end{definition}

Candidates may use different \(\epsilon,\delta\) to generate their updates. We score them at fixed \(G,\Sigma,T_\phi\) and Frobenius budget. For \(T_\delta\) we abbreviate the score to \(Z_{\mathrm{YH}}\). With \(G=\Sigma=I_2\) and \(\delta=0\), the two equally aligned steps above score \(0\) and \(1/2\).

For nonzero \(G\), when the response is nonnegative on every axis, the floor is the largest multiple of \(T_\phi\) dominated by the update's signed response.
\begin{equation}
\sym(UG^\top)\succeq Z_{\mathrm{YH},\phi}(U)T_\phi .
\label{eq:signedlmi}
\end{equation}
This local bound holds even on an axis chosen after seeing which signals persist.

\subsection{The Optimal Allocation and Exact Muon}

\noindent\begin{minipage}{\linewidth}
\begin{theorem}[Optimal descent shaping]
\label{thm:signed}
Let \(G\in\mathbb R^{m\times n}\) be nonzero, with \(\Sigma\succ0\) and a shared descent template \(T_\phi\). Set \(H=GG^\top\) and let \(Y\in\mathbb R^{m\times m}\) be the unique symmetric solution of
\[
\frac{YH+HY}{2}=T_\phi,\qquad
Y|_{\ker G^\top}=0.
\]
Under \(\fro{U}=1\), the unique maximizer of \(Z_{\mathrm{YH},\phi}\) is \(U_\star=YG/\fro{YG}\), with \(Z_{\mathrm{YH},\phi}(U_\star)=1/\fro{YG}>0\).
\end{theorem}\end{minipage}

The solution defines \textbf{YHO}. The key is that \(Y\succeq0\) certifies optimality. Pairing \eqref{eq:signedlmi} with \(Y\) bounds the floor by \(\inner{YG}{U}/\fro{YG}^2\), tight for \(U_\star\) (Appendix~\ref{app:yho-proof}). Write \(G=PSR^\top\) on its positive singular support of rank \(r\). For \(\Sigma=\gamma I\) and \(\delta=0\), exact Muon \(U_{\rm M}=PR^\top/\sqrt r\) is the unique maximizer:
\begin{equation}
U_{\rm M}G^\top=PSP^\top/\sqrt r=\sqrt{\gamma/r}\,T_0 .
\label{eq:muon-signed}
\end{equation}
Every identifiable axis receives the same fraction of reference decrease, including axes between singular vectors.

\begin{figure*}[t]\centering
\includegraphics[width=.88\linewidth]{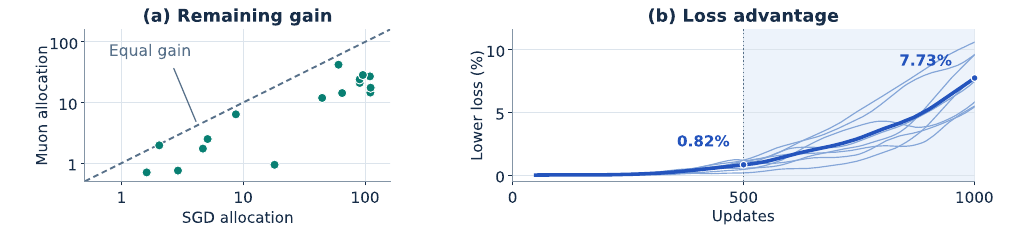}
\caption{Deep chain. (a) Remaining gain along the same direction (millionths of loss) at matched RMS. (b) Trailing-50 loss reduction from favoring weak signals at equal first-order descent. Thin lines show eight SGD forks, the thick line their mean. Shading marks the extension.}
\label{fig:selection}
\end{figure*}

\noindent\textbf{From directional gain to actual loss reduction.}
On a left singular axis of singular value \(s_i>0\), the ratio of Muon's \(D_h\) to that of normalized SGD is \(\fro{G}/(\sqrt r\,s_i)\). At the common start in Proposition~\ref{prop:valley-loss-rate}, the mean gradient gives \(\fro{G}=q\), \(r=2\) and \(s_\parallel=b\). With \(\Delta_2 L=L_0-L_2\),
\[
\frac{D_{e_2}(U_{\rm M})}{D_{e_2}(U_{\rm SGD})}
=\frac{q}{\sqrt{2}\,b}
=\frac{\Delta_2 L^{\rm M}}{\Delta_2 L^{\rm SGD}} .
\]
Here the PS contributes twice its predicted downhill gain, and the CS contributes zero net loss change. This explains why the local ratio predicts the two-step advantage.\par

The weight \(1-\epsilon\) controls how strongly the inputs influence the template. The scale \(\delta\) sets the reference displacement of weak modes. For \(\epsilon=1\), \(\Sigma=\gamma I\) and the current gradient gives singular weights proportional to \(s_j/\sqrt{s_j^2+\gamma\delta^2}\). At \(\delta=0\) they give exact Muon. As \(\delta\to\infty\), the direction converges to normalized SGD (Figure~\ref{fig:yho-design-space}, Appendix~\ref{app:signed-reference}).

\subsection{The Fast Training Update}
\label{sec:fast}

The Sylvester solution \(YG\) is the minimum-Frobenius-norm matrix with signed response \(T_\delta\). The reference \(V_\delta\) already gives the same response, so \textbf{Fast YHO} normalizes it directly:
\begin{equation}
\boxed{U_{\rm fast}=\operatorname{normalize}_F
 \!\left[(C+\delta^2 I)^{-1/2}G\Sigma^{-1}\right].}
\label{eq:fast-update}
\end{equation}
\noindent\begin{minipage}{\linewidth}
\begin{corollary}[Approximation guarantee for Fast YHO]
\label{cor:fast-guarantee}
Under Theorem~\ref{thm:signed} with \(T_\phi=T_\delta\), let \(\delta\ge 0\) and \(\kappa=\lambda_{\max}(\Sigma)/\lambda_{\min}(\Sigma)\). With exact matrix functions in \eqref{eq:fast-update},
\[
\begin{aligned} \frac{2\sqrt{\kappa}}{1+\kappa}
&\le \frac{Z_{\mathrm{YH},\phi}(U_{\rm fast})}{Z_{\mathrm{YH},\phi}(U_\star)}\\
&= \frac{\fro{YG}}{\fro{V_\delta}}
= \inner{U_\star}{U_{\rm fast}}
\le 1 .\end{aligned}
\]
Some rank-one gradients attain the lower bound. For isotropic \(\Sigma\), \(U_{\rm fast}=U_\star\).
\end{corollary}\end{minipage}

Appendix~\ref{app:fast-guarantee} proves sharpness. Algorithm~\ref{alg:fast-yho} in Appendix~\ref{app:fast-implementation} implements the update.

At zero scale Fast YHO and Muon can each lead on a fixed template. The exact fast formula outscores Muon in 32 of 36 frozen TinyGPT tests (Appendix~\ref{app:fast-vs-muon}). Training may use momentum and an approximate polar factor.

\section{What Remains After Many Steps?}
\label{sec:evidence}

At fixed step length, oscillations in the CS leave less for the PS. How does allocation affect remaining gains and later loss? We match batches and matrix update RMS and use \(\delta=0\) unless noted (TinyGPT in Appendix~\ref{sec:transformer-check}).

\begin{figure*}[t]
\centering
\includegraphics[width=.89\linewidth]{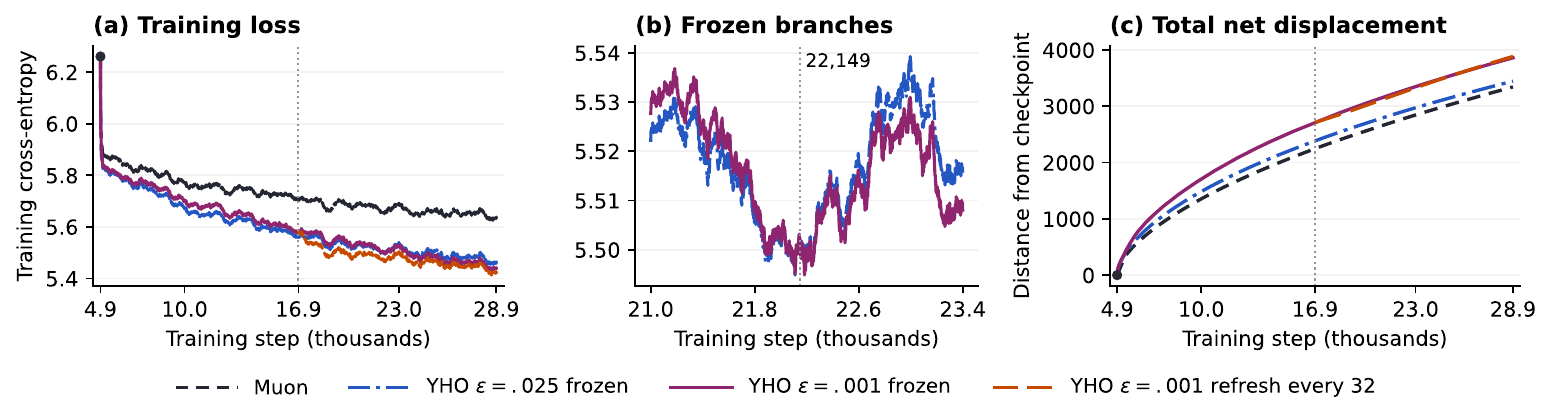}
\caption{Qwen2 from step 4,900. (a) Trailing loss (up to 500 steps). (b) Frozen branches cross. (c) Hidden-weight net displacement from the checkpoint. The \(\epsilon=.001\) arms split at step 16,900.}
\label{fig:qwen-long}
\end{figure*}

\subsection{Does Prior Allocation Select What Remains?}
\label{sec:deep-chain}
Our 64-layer, width-32 linear chain fits 2,048 fixed examples from a nearly rank-one linear teacher. Under squared loss every local minimum is global~\citep[Thm.~1]{laurent2018linear}. One layer can realize the teacher and the rest the identity, so the minimum is zero.

At per-layer RMS \(5\times10^{-5}\), Muon initially trails normalized SGD but overtakes it at step 952 in trailing-50 loss (Appendix~\ref{app:chain-from-initialization}). On the SGD plateau adjacent steps have median cosine \(-0.99973\).

From SGD step 6,628, the sum of \(-\inner{G_t}{\Delta W_t}\) across layers and steps first exceeds the starting loss on step four and reaches \(157\) times that loss in 500 steps. Loss falls only from \(0.06612\) to \(0.06523\).

We project the mean of the preceding 64 weight gradients off the span of their fluctuations. At matched RMS the frozen negative residual lowers loss separately at all 500 states, versus 250 for the negative mean (Appendix~\ref{app:hidden-direction}). Along this direction Muon's mean signed step is \(38.31\) times SGD's. Applied alone, this component yields \(37.12\) times the mean decrease.

Does earlier travel deplete this opportunity? We swap SGD's and Muon's signed steps along this direction at fixed per-layer step norms. We average the best decrease on a grid of feasible lengths over steps 451--500. Across four new seeds, two starts and both optimizers, Muon's allocation travels farther and leaves less gain in all 16 pairs (median reduction \(73.2\%\), Figure~\ref{fig:selection}a). This supports DSS on the same direction. Refitting gives mixed results (Appendix~\ref{app:selection-ray}).

This swap explains only about \(5\%\) of the tail-loss gap. Components whose gradient projections reversed before the switch explain \(58.36\) and \(56.51\) percentage points at two switches despite over \(99.7\%\) cancellation between adjacent SGD proposals (Appendix~\ref{app:allocation-exchange}). Reallocation can itself change which components cancel.

One weight direction can move several output axes. What do the axes scored by OSDS reveal? From each layer's preceding 64 output gradients alone, we remove the two leading fluctuation modes and extract a fixed perturbation \(hq^\top\) from the negative residual mean. Vector \(q\) specifies signed motion by sample on axis \(h\). All 945 perturbations (63 layers, five seeds, three windows) lower loss separately at all 500 subsequent SGD states. At matched matrix RMS on these states, Muon's mean signed step along the perturbation is \(16.51\) times SGD's and its mean predicted decrease \(\eta D_h\) on the full axis is \(4.47\) times SGD's (Appendix~\ref{app:output-probes}).

\subsection{Can Equal Predicted Gains Lead to Different Losses?}
\label{sec:long-sgd-crossover}

By the chain rule, two paths from one start on a smooth loss have identical losses if gradient--velocity inner products match at all times. What if they match only at step starts? We compare two Fast YHO rules at equal step length and first-order decrease. The second downweights the weaker half of active modes before matching.

We test and discard both proposals at 500 common SGD states per start (five starts per seed). The first rule gives a higher floor throughout (median ratio of means \(3.99\)). Mean one-step losses differ by less than \(1.11\times10^{-10}\) at the eight SGD starts (6,000 and 8,000). At the other twelve, the first gives higher loss at every common state.

We then run both paths, matching step norms and inner products with each path's own gradient at every layer and step (Appendix~\ref{app:matched-descent}). The first rule lowers mean loss over steps 451--500 in 16 of 20 pairs, four per seed, including all eight SGD pairs. Extending to 1,000 steps (exploratory) gives 18 wins in 20 final windows. All eight SGD gaps widen, with mean relative loss reduction rising from \(0.82\%\) to \(7.73\%\) (Figure~\ref{fig:selection}b).

With the linear terms matched, the gap sums differences in the within-step remainders (Appendix~\ref{app:matched-descent}). Matching gradient cosine instead allows unequal linear terms and gives only 7 wins in 20. No seed meets the joint criterion of four wins in five under both controls.

\begin{figure}[!b]\centering
\includegraphics[width=.94\linewidth]{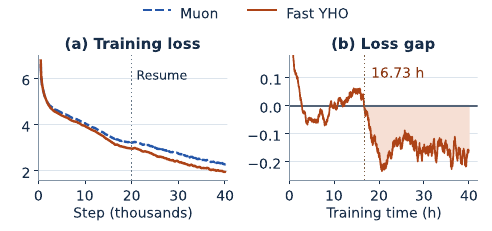}
\caption{4B training. (a) Trailing 500-step loss. (b) Fast YHO minus Muon at matched training time.}
\label{fig:moonlight-4b-loss}
\end{figure}

\textbf{An auxiliary prediction.} At matched step lengths, net displacement measures motion surviving cancellation. A larger PS allocation may raise displacement before lowering loss. From SGD step 6,000 we freeze input metrics and match RMS. At update 2,000 Fast YHO with \(\epsilon=10^{-4}\) has moved farther than with \(.025\) (\(7.50\) vs.\ \(7.07\)) yet has \(34.9\%\) higher trailing-500 loss. It leads in trailing-50 loss from 8,389 onward. At 12,000 its final-500 loss is \(55.7\%\) lower (Appendix~\ref{app:chain-readouts}).

\begin{figure*}[t]
\centering
\includegraphics[width=\linewidth]{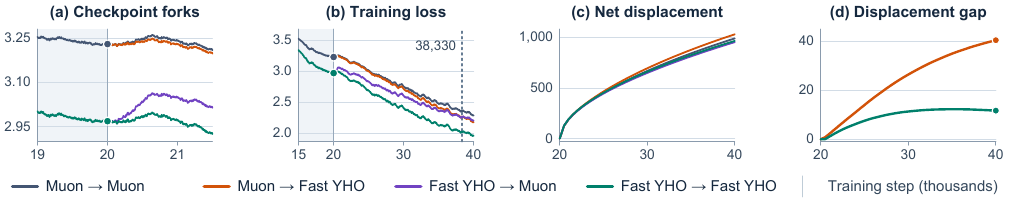}
\caption{4B switches. (a,b) Trailing 500-step loss near the 20k forks and through 40k (dotted crossover). (c) Net displacement of 217 hidden matrices every 500 steps. (d) Fast YHO minus Muon from each start (orange from Muon, green from Fast YHO).}
\label{fig:4b-switch}
\end{figure*}

\subsection{How Much Descent Remains on Qwen2 Plateaus?}
\label{sec:qwen-plateau}

Does this delay recur in language models? Both sizes use OpenWebText-100K as in Moonlight's Muon example \citep{gokaslan2019openwebtext,elriggsowt100k,moonlightmuon}. Following nanoGPT \citep{karpathy2022nanogpt}, we hold out \(0.05\%\) for validation (50 documents, seed 2357).

From seven plateaus on one Qwen2 Muon run~\citep{yang2024qwen2}, pairs train for 2,000 steps at matrix RMS \(5\times10^{-4}\), zero matrix momentum and identical auxiliary settings. With frozen metrics, Fast YHO lowers final-500 loss at all seven starts for all five \(\epsilon\) values, by \(0.050\)--\(0.061\) at the selected \(\epsilon=.025\) (Table~\ref{tab:qwen-plateau}, Appendix~\ref{app:qwen-sweep}).

\textbf{Displacement before loss.} Over steps 4,900--28,900, Muon and three Fast YHO branches share batches, update RMS and zero momentum. At 16,900 frozen \(\epsilon=.001\) has moved \(13.7\%\) farther than frozen \(.025\) yet trails in loss. Its sustained trailing-500 lead begins at 22,149, at least 5,249 steps later. Fast YHO beats Muon by \(0.17382\)--\(0.21237\) in final-500 loss, with the largest gain at a 32-step refresh interval (Figure~\ref{fig:qwen-long}).

\subsection{Can Reallocation Overcome a Head Start at 4B?}
\label{sec:4b-run}

Muon~\citep{liu2025muon} and Fast YHO (\(\epsilon=.025\)) train a 3.98B decoder from identical weights on the same 327.68 million tokens sampled with replacement.

Fast YHO trails by \(0.1506\) over the first 500 steps but leads in trailing-500 loss from step 1,747. Its lead grows from \(0.2604\) at cosine decay's end (20k) to \(0.3298\) after low-rate continuation (40k). At equal time it leads from 16.73 hours, by \(0.1594\) when Muon finishes (Figure~\ref{fig:moonlight-4b-loss}, Appendix~\ref{app:moonlight-4b-time}).

\textbf{From each checkpoint.}
Both runs fork at step 20,000 with matched momentum, AdamW state, batches, learning rates and pre-decay matrix update RMS. From each start Fast YHO has lower loss in all 40 disjoint 500-step blocks and greater displacement of 217 hidden matrices (including decay) at each block end. Final loss leads are \(0.1113\) from Muon and \(0.2464\) from Fast YHO.

Across starts, Fast YHO takes over the trailing Muon model (orange) and Muon the leading Fast YHO model (purple). Orange first leads in trailing loss at 38,327 and stays ahead from 38,330, finishing at \(2.1724\) versus \(2.2003\) (Figure~\ref{fig:4b-switch}).

\begin{figure}[t]\centering
\includegraphics[width=.94\linewidth]{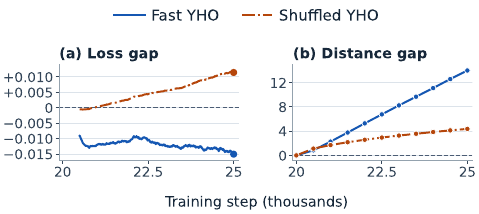}
\caption{4B metric permutation. Trailing 500-step loss and net displacement of 217 hidden matrices relative to Muon from the same checkpoint.}
\label{fig:geometry-ablation}
\end{figure}

\begingroup\clubpenalty=10000\relax\textbf{Permuting the input axes.}
From the Muon checkpoint we permute the metric's input axes at each refresh, preserving its spectrum. In the last 500 of 5,000 steps Fast YHO leads Muon by \(0.0150\) in loss, while Shuffled YHO trails by \(0.0114\). The permutation also removes \(68.8\%\) of Fast YHO's extra net displacement over Muon (Figure~\ref{fig:geometry-ablation}, Appendix~\ref{app:geometry-ablation}).

\par\endgroup

\section{Related Work}
\label{sec:related}
\textbf{From plateaus to remaining descent.}
Loss can stabilize away from stationarity~\citep{zhang2022stationary}. Loss landscapes~\citep{li2018landscape}, stagewise learning~\citep{saxe2014} and gradient oscillations~\citep{cohen2021,cohen2025} offer different accounts of slow progress. HVAdam~\citep{zhang2025hvadam} frames the Valley Dilemma and estimates a hidden downhill direction from successive gradients. \citet{wen2024} quantify how learning rate decay reduces wall loss. DSS asks how much descent earlier steps leave along a given direction. The intervention in Section~\ref{sec:deep-chain} measures what remains within a fixed budget.

\textbf{What does a step predict?}
Momentum combines gradients from backpropagation~\citep{rumelhart1986,sutskever2013}, while AdaGrad and Adam rescale coordinates~\citep{duchi2011,kingma2014adam}. For deep linear networks with squared loss at Gaussian initialization in a joint depth and width limit, a leading-mode projection predicts relative first-order descent and its square predicts relative curvature~\citep{zhang2026square}. On a nearly rank-one target, polar and rescaled sign steps gave similar first decreases but diverged later~\citep[Fig.~2]{zhang2026square}. Section~\ref{sec:long-sgd-crossover} matches the linear term at every step.

\textbf{Why Muon works.}
Spectral trust regions recover the polar step~\citep{kovalev2025}. Activation bounds compare separately sized steps~\citep{davis2025spectral}. Fixed-mode analyses~\citep{ma2026preconditioning} leave open what happens between moving singular axes. Other accounts study spectral and Hessian projections~\citep{wu2026,kim2026amuse}, tail learning, spectral resolution and overshoot~\citep{wang2026muon,paquette2026phases,shen2026river}. Following the downhill output direction explains which gains survive a round trip at equal step length, even as the singular frame turns.

\textbf{Designing the allocation.}
K-FAC uses activations to approximate curvature~\citep{martens2015}. Spectral methods vary singular weights~\citep{shumaylov2026,wu2026}. OSDS uses the inputs that form the gradient to measure output motion and set a common reference for descent.

\section{Discussion and Conclusion}
\label{sec:stall-intervention}

Our cone and valley yield nearly identical SGD gradient norms and similarly flat loss curves. What survives a round trip separates them. In the chain, even redistributing the same predicted decrease changes later loss.

DSS suggests a test for any optimizer. Give a direction more travel and measure what remains along it. In the chain more travel left less gain. The output gradients alone revealed persistent descent in every hidden layer. At the same states Muon assigned them more of the step on average than normalized SGD did. Before persistence is known, OSDS protects a share of predicted descent on each identifiable output axis, explaining exact Muon's advantage in our valley and yielding YHO.

We believe that training can appear trapped near a sharp minimum when oscillations in the CS claim so much of each step that little remains for progress in the PS. The gradient tells us where loss falls most steeply today. How far we can still descend may depend on where we have scarcely moved.

\clearpage
\bibliography{refs}
\bibliographystyle{icml2027}
\clearpage
\appendix
\onecolumn
\section{Proof of Theorem~\ref{thm:signed}}
\label{app:yho-proof}

\begin{proof}
Let \(\mathcal S=\operatorname{range}G\). For any \(h\),
\[
h^\top Hh=\|G^\top h\|_2^2,\qquad
h^\top Ch=\|\Sigma^{-1/2}G^\top h\|_2^2.
\]
Thus \(H\) and \(C\) have the same kernel \(\mathcal S^\perp\). The construction of \(T_\phi\) gives a positive definite restriction to \(\mathcal S\) and zero on \(\mathcal S^\perp\).

\paragraph{Solving the Sylvester equation.}
Write \(H_{\mathcal S}\) and \(T_{\mathcal S}\) for the restrictions of \(H\) and \(T_\phi\) to \(\mathcal S\). In an orthonormal eigenbasis of \(H_{\mathcal S}\), whose eigenvalues are \(\lambda_i>0\), the entries of the unique solution are
\[
(Y_{\mathcal S})_{ij}=\frac{2(T_{\mathcal S})_{ij}}{\lambda_i+\lambda_j}.
\]
This solution also has the integral representation
\[
Y_{\mathcal S}=2\int_0^\infty
  e^{-tH_{\mathcal S}}T_{\mathcal S}e^{-tH_{\mathcal S}}\,dt.
\]
The integral converges because \(H_{\mathcal S}\) is positive definite. Differentiating the integrand in \(t\) and evaluating the boundary terms gives the Sylvester equation. The integrand is positive semidefinite at each \(t\), so the zero extension \(Y\) of \(Y_{\mathcal S}\) satisfies \(Y\succeq0\) and \(\sym(YH)=T_\phi\) on the full output space. In particular, \(YG\ne0\), since \(T_\phi\ne0\).

\paragraph{Bounding the score of any unit update.}
Symmetry and cyclicity of the trace give
\begin{align*}
\operatorname{tr}\bigl(Y\sym(UG^\top)\bigr)&=\operatorname{tr}(YUG^\top)=\inner{YG}{U},\\
\operatorname{tr}(YT_\phi)
&=\tfrac12\operatorname{tr}(Y^2 H+YHY)
=\operatorname{tr}(Y^2 H)=\fro{YG}^{\,2}.
\end{align*}
Consider any \(U\) with \(\fro{U}=1\) and \(Z_{\mathrm{YH},\phi}(U)>0\). By \eqref{eq:signedlmi}, the difference of the two matrices in that bound is positive semidefinite. Its trace pairing with \(Y\succeq0\) is nonnegative. Applying the identities above and Cauchy--Schwarz yields
\begin{equation}
Z_{\mathrm{YH},\phi}(U)\fro{YG}^{\,2}
\le \inner{YG}{U}
\le \fro{YG}\fro{U}=\fro{YG}.
\label{eq:yho-bound}
\end{equation}
Therefore \(Z_{\mathrm{YH},\phi}(U)\le1/\fro{YG}\).

\paragraph{Attainment and uniqueness.}
Set \(U_\star=YG/\fro{YG}\). Then \(\fro{U_\star}=1\) and
\[
\sym(U_\star G^\top)=\frac{T_\phi}{\fro{YG}}.
\]
Every identifiable output axis attains the positive ratio \(1/\fro{YG}\) in \eqref{eq:zyh}. Thus \(U_\star\) attains the upper bound. Any unit update attaining that bound must attain equality in Cauchy--Schwarz in \eqref{eq:yho-bound}. The positive inner product fixes its sign, and the unit norm fixes its scale, giving \(U=U_\star\).
\end{proof}

\paragraph{Alignment bounds.}
Suppose \(G\ne0\), \(\fro{U}=1\), and \(D_h(U)\ge0\) for every unit vector \(h\). The trace pairing used in \eqref{eq:yho-bound} and the trace of \eqref{eq:signedlmi} then give, respectively,
\[
\inner{U_\star}{U}\ge
\frac{Z_{\mathrm{YH},\phi}(U)}{Z_{\mathrm{YH},\phi}(U_\star)},
\qquad
\alpha(U;G)\ge
\frac{Z_{\mathrm{YH},\phi}(U)\operatorname{tr}(T_\phi)}{\fro{G}}.
\]

\subsection{Proof of Corollary~\ref{cor:fast-guarantee}}
\label{app:fast-guarantee}

Set \(B=\Sigma^{-1}\), \(F_\delta=(C+\delta^2 I)^{-1/2}\), and \(A=F_\delta G\). At \(\delta=0\), take the inverse square root on \(\mathcal S=\operatorname{range}G\) and set it to zero on \(\mathcal S^\perp\). Then \(V_\delta=AB\) and \(V_\delta G^\top=T_\delta\). The normalized fast update therefore attains \(1/\fro{V_\delta}\) on every identifiable output axis. Theorem~\ref{thm:signed} gives the score ratio \(\fro{YG}/\fro{V_\delta}\). Also,
\[
\inner{YG}{V_\delta}=\operatorname{tr}(YT_\delta)=\fro{YG}^{\,2},
\]
which gives the cosine identity after normalization.

For the lower bound, symmetry of \(F_\delta\) and the Sylvester equation give
\[
\inner{YG}{A}
=\operatorname{tr}\bigl(F_\delta\sym(YH)\bigr)
=\operatorname{tr}(F_\delta T_\delta)
=\inner{A}{AB}.
\]
By Cauchy--Schwarz, \(\fro{YG}\fro{A}\ge\inner{A}{AB}\). Write \(a=\lambda_{\min}(B)\) and \(b=\lambda_{\max}(B)\). Each eigenvalue of \(B\) lies in \([a,b]\), so \(B^2+abI\preceq(a+b)B\). Taking its trace pairing with \(A^\top A\) gives
\[
2\sqrt{ab}\,\fro{A}\fro{AB}
\le \fro{AB}^{\,2}+ab\fro{A}^{\,2}
\le (a+b)\inner{A}{AB}.
\]
Combining the inequalities yields \(\fro{YG}/\fro{V_\delta}\ge 2\sqrt{ab}/(a+b)\). Since \(b/a=\kappa\), this gives the claimed lower bound. The upper bound follows from the cosine identity for unit directions. When \(\kappa=1\), the cosine is one, so the directions coincide.

\paragraph{Rank-one equality.}
For any \(0<a\le b\), take \(B=\operatorname{diag}(a,b)\) and the one-row gradient \(G=(\sqrt b,\sqrt a)\). The Sylvester solution \(Y\) and the multiplier \(F_\delta\) are positive scalars. Thus \(U_\star=G/\fro{G}\) and \(U_{\rm fast}=GB/\fro{GB}\) for every \(\delta\ge 0\), and
\[
\inner{U_\star}{U_{\rm fast}}
=\frac{2ab}{\sqrt{a+b}\sqrt{ab(a+b)}}
=\frac{2\sqrt{ab}}{a+b}.
\]

\section{How the Signal Scale Sets the Signed-Descent Reference}
\label{app:signed-reference}
\begin{figure}[htbp]
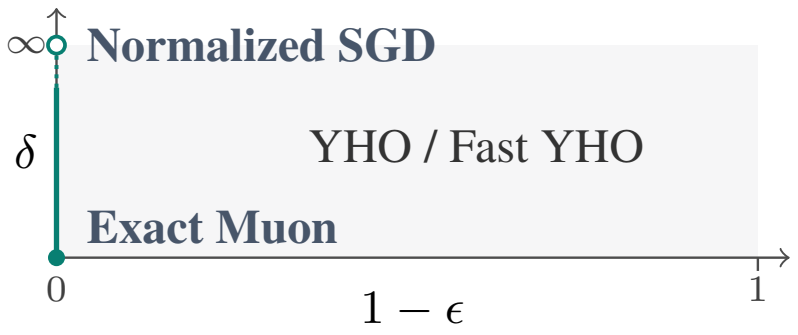
\centering

\yhodesignspace{Exact Muon}{Normalized SGD}
\caption{The two controls at matched RMS. YHO and ideal Fast YHO coincide on the isotropic edge.}
\label{fig:yho-design-space}
\end{figure}

\subsection{Why the Axis-Specific Maximum Can Give a Zero Optimal Floor}
\label{app:axiswise-ceiling}
Take \(\Sigma=I_2\) and \(G=C=\operatorname{diag}(1,0)\). Write \(e_1=(1,0)^\top\). For any identifiable unit axis \(h\), the greatest decrease available at unit feature displacement on that axis is \(\sqrt{h^\top Ch}=|h^\top e_1|\). The resulting best worst-axis fraction satisfies
\[
\max_{\fro{U}=1}\ \inf_{\substack{\|h\|_2=1\\G^\top h\ne0}}
\frac{h^\top UG^\top h}{\sqrt{h^\top Ch}}=0 .
\]
To see why, let \(Ue_1=(u,v)^\top\) for any fixed update. For \(0<a<1\), both axes \(h_\pm=(a,\pm\sqrt{1-a^2})^\top\) carry signal. Their ratios are \(ua\pm v\sqrt{1-a^2}\). The smaller ratio tends to \(-|v|\) as \(a\downarrow0\), so every update has infimum at most zero. Conversely \(U=e_1e_1^\top\) has unit Frobenius norm and gives the ratio \(|h^\top e_1|\) on every identifiable axis. Its infimum is zero, attaining the displayed maximum.

The same \(U=e_1e_1^\top\) also shows how changing the reference resolves the problem. Its motion along \(h_\pm\) carries a factor \(a\), and the gradient projected onto that axis carries another factor \(a\), giving descent \(a^2\). An update chosen separately for \(h_\pm\) could direct a full unit of motion there and obtain \(a\). A single reference that gives the signal mode its full unit, \(V_0=e_1e_1^\top\), delivers \(a^2\) on those same axes. Against this common reference, \(U\) achieves a fraction of one on every identifiable axis. This example gives the zero-scale case of the construction below.

\subsection{Assembling the Zero-Scale Reference from Single-Axis Optima}
\label{app:assemble-vzero}
Let \(X=[x_1,\ldots,x_N]\) and \(\Gamma=[g_1,\ldots,g_N]\). Assume \(XX^\top\) is invertible. In this derivation the budget is the empirical feature RMS. The update \(-V\) gives the whole batch the displacement \(-VX\). Reading this batch on a fixed unit output axis \(h\) gives the optimization problem
\[
\max_V\ \frac{h^\top VX\Gamma^\top h}{N}
\qquad\text{subject to}\qquad
\frac{h^\top VXX^\top V^\top h}{N}\le1 .
\]
Suppose \(X\Gamma^\top h\ne0\). A sufficiently small positive multiple of \(V=\Gamma X^\top\) is feasible and gives positive descent. Scaling a positive-descent update up to the boundary improves its objective, so an optimum uses unit RMS. With multiplier \(\lambda/2\) on the squared budget, stationarity gives
\[
hh^\top\Gamma X^\top=\lambda hh^\top VXX^\top .
\]
Under a perturbation \(\Delta V\), the derivatives of the objective and the squared budget are, respectively,
\[
\frac{h^\top\Delta V X\Gamma^\top h}{N},\qquad
\frac{2h^\top\Delta VXX^\top V^\top h}{N}.
\]
Equating the coefficients of every entry of \(\Delta V\) gives the stationarity equation. Left multiplication by \(h^\top\) uses \(h^\top h=1\). Right multiplication by \((XX^\top)^{-1}\) then gives
\[
h^\top V=\frac{h^\top\Gamma X^\top(XX^\top)^{-1}}{\lambda},
\qquad
\lambda=\sqrt{h^\top\Gamma X^\top(XX^\top)^{-1}X\Gamma^\top h/N}.
\]
The positive root gives descent. It follows by multiplying the first equality on the right by \(X\), squaring the row norm and imposing unit RMS. Cauchy--Schwarz in the \(XX^\top\) metric bounds the objective by \(\lambda\) for every feasible \(V\). The displayed row attains this bound. Multiplying the row on the left by \(h\) gives a matrix with precisely this readout and zero response on every perpendicular axis.

Single-axis optima can be added on \emph{any} orthonormal output basis: reading the sum on a basis axis removes all the other terms. We choose the following basis for an additional reason. It also makes the resulting rows of sample displacements mutually orthogonal. Take \(h_j\) satisfying
\[
\frac1N\Gamma X^\top(XX^\top)^{-1}X\Gamma^\top h_j=\sigma_j^2h_j .
\]
For \(\sigma_j>0\), the scalar \(\lambda\) just computed equals \(\sigma_j\). The single-axis optimizer with zero perpendicular response is therefore \(h_jh_j^\top\Gamma X^\top(XX^\top)^{-1}/\sigma_j\). Sum these optimizers and apply the result to the original inputs:
\[
V_0=\sum_{j:\sigma_j>0}\frac{h_jh_j^\top}{\sigma_j}\Gamma X^\top(XX^\top)^{-1},
\qquad
h_k^\top V_0X=\frac{h_k^\top\Gamma X^\top(XX^\top)^{-1}X}{\sigma_k}
\quad(\sigma_k>0).
\]
The second equality follows because \(h_k^\top h_j=0\) for \(j\ne k\) and \(h_k^\top h_k=1\). Thus the same batch update reproduces the entire optimal single-axis response on each signal mode. Reading any zero mode gives zero. Explicitly, the squared RMS and the signed decrease on mode \(k\) are
\begin{align*}
\frac{\|h_k^\top V_0X\|_2^2}{N}
 &=\frac{h_k^\top\Gamma X^\top(XX^\top)^{-1}X\Gamma^\top h_k}{N\sigma_k^2}
 =1,\\
\frac{h_k^\top V_0X\Gamma^\top h_k}{N}
 &=\frac{h_k^\top\Gamma X^\top(XX^\top)^{-1}X\Gamma^\top h_k}{N\sigma_k}
 =\sigma_k .
\end{align*}
The norm calculation uses \((XX^\top)^{-1}XX^\top(XX^\top)^{-1}=(XX^\top)^{-1}\). The last equality in each line uses the eigenvalue equation above.

Finally, substitute \(\Sigma_x=XX^\top/N\), \(G=\Gamma X^\top/N\), and \(C=G\Sigma_x^{-1}G^\top\). The matrix defining the modes is \(C\), the common right factor in \(V_0\) is \(G\Sigma_x^{-1}\), and the sum of weighted projectors is \((C^{1/2})^\dagger\). Hence
\[
V_0=(C^{1/2})^\dagger G\Sigma_x^{-1},\qquad
V_0G^\top=(C^{1/2})^\dagger C=C^{1/2}=T_0 .
\]
These identities include rank-deficient \(C\): the sum acts as zero on its kernel and is independent of the chosen basis within a repeated eigenspace. On an arbitrary unit axis \(h\), the shared update delivers \(h^\top C^{1/2}h\); equality with the single-axis maximum \(\sqrt{h^\top Ch}\) holds on each signal eigenspace.

\paragraph{What changes in another orthonormal basis?}
For any orthonormal basis \(q_j\), set \(d_j=\sqrt{q_j^\top C q_j}\). Summing the single-axis solutions on its signal axes gives \(V_Q=\sum_{j:d_j>0}q_jq_j^\top G\Sigma_x^{-1}/d_j\). This attains unit RMS and maximum descent on every chosen axis with \(d_j>0\). For \(d_i,d_j>0\), the mean product of two displacement rows is
\[
\frac{(q_i^\top V_QX)(q_j^\top V_QX)^\top}{N}
=\frac{q_i^\top Cq_j}{d_i d_j}.
\]
Output-axis orthogonality \(q_i^\top q_j=0\) alone permits a nonzero mean product. The eigenbasis of \(C\) diagonalizes these products. In that basis the batch displacement second moment \(V_0\Sigma_x V_0^\top\) is the orthogonal projector onto \(\operatorname{range}C\), so every unit axis in the signal space has unit displacement RMS, including mixtures of modes. This choice is intrinsic to the observed signal geometry and gives the same matrix under rotations within a repeated eigenspace.

\subsection{Constructing the Shared Reference}
\paragraph{The shared reference and its displacement budget.}
Let \(h_j\) be an orthonormal eigenbasis of \(C=G\Sigma^{-1}G^\top\) with eigenvalues \(\sigma_j^2\). Write \(k_j=\Sigma^{-1/2}G^\top h_j\), so \(\|k_j\|_2=\sigma_j\). In input metric coordinates the displacement of \(V\) is \(a=\Sigma^{1/2}V^\top h_j\) and the decrease is \(k_j^\top a\). Introduce a scalar reserve \(b\ge0\) sharing the unit quadratic budget with the displacement. The reference solves
\[
\max_{\|a\|_2^2+b^2\le1,\ b\ge0}\bigl(k_j^\top a+\delta b\bigr).
\]
Aligning \(a\) with \(k_j\) reduces the problem to maximizing \(\sigma_j\|a\|_2+\delta b\) inside the unit disk. By Cauchy--Schwarz the maximum is attained by taking \((a,b)\) in the direction of \((k_j,\delta)\) with unit norm whenever this vector is nonzero. On an axis with no signal we set the displacement to zero, including when \(\delta=0\). Thus the reference on the entire basis is
\[
\Sigma^{1/2}V_\delta^\top h_j=
\begin{cases}
\dfrac{\Sigma^{-1/2}G^\top h_j}{\sqrt{\sigma_j^2+\delta^2}},
   & \sigma_j>0,\\[5pt]
0, & \sigma_j=0 .
\end{cases}
\]
For \(\sigma_j>0\) this is the axis-optimal direction, with norm \(\sigma_j/\sqrt{\sigma_j^2+\delta^2}\). The reference decrease counts only the displacement term \(k_j^\top a=\sigma_j^2/\sqrt{\sigma_j^2+\delta^2}\). The displacement on \(h_j\) pairs to zero with \(k_i\) for \(i\ne j\), since the signal vectors have Gram matrix \((h_i^\top C h_j)_{ij}\). Consequently,
\[
D_h(V_\delta)
=\sum_{j:\,\sigma_j>0}(h^\top h_j)^2
  \frac{\sigma_j^2}{\sqrt{\sigma_j^2+\delta^2}}
=h^\top T_\delta h .
\]
At \(\delta=0\) the coefficient on a signal eigenaxis is \(\sigma_j\), so \(T_0=C^{1/2}\).

\paragraph{Rank-deficient limit of the shared floor.}
Suppose \(G\ne0\) and \(D_h(U)\ge0\) for every unit vector \(h\). Since \(D_h(U)=h^\top\sym(UG^\top)h\), we have \(\sym(UG^\top)\succeq0\). For \(k\in\ker G^\top\), \(k^\top UG^\top k=0\). A positive semidefinite matrix annihilates any vector on which its quadratic form vanishes, so \(\sym(UG^\top)k=0\). Also \(T_\delta k=0\). With \(h=k+\rho v\) and \(v\) a unit vector in \(\operatorname{range}G\), both quadratic forms are \(\rho^2\) times their values on \(v\). Their ratio equals the ratio on \(v\) for every \(\rho>0\), including when \(\delta=0\). On the kernel both forms vanish, so the inequality in \eqref{eq:signedlmi} is equivalent to bounding the ratios from below on all identifiable axes.

\paragraph{Isotropic inputs.}
If \(\Sigma=\gamma I\), write \(G=P\operatorname{diag}(s_j)R^\top\) on its positive singular modes. On each such mode \(H\) has eigenvalue \(s_j^2\) and \(T_\delta\) has eigenvalue \((s_j^2/\gamma)/\sqrt{s_j^2/\gamma+\delta^2}\). The Sylvester equation then gives \(Y\) diagonal on that basis, with eigenvalues \(1/[\gamma\sqrt{s_j^2/\gamma+\delta^2}]\). Hence \(YG\) has weights proportional to \(s_j/\sqrt{s_j^2+\gamma\delta^2}\). They are equal at \(\delta=0\). After normalization they tend to the weights of \(G/\fro{G}\) as \(\delta\to\infty\).

\subsection{The Fast Update Relative to Muon}
\label{app:fast-vs-muon}

\paragraph{Exact comparison at zero reference signal scale.}
Write \(G=PSR^\top\) on its positive singular support of rank \(r\). At \(\delta=0\), set \(D=R^\top\Sigma^{-1}R\), \(T=(SDS)^{1/2}\), and let \(R_\perp\) span the orthogonal complement of the gradient row space. At matched input metric and Frobenius budget, the exact fast formula has a strictly higher floor than exact Muon if and only if
\begin{equation}
\sqrt r\,\lambda_{\max}(S^{-1/2}TS^{-1/2})>\fro{V_0}.
\label{eq:fast-beats-muon}
\end{equation}
When \(S\) and \(D\) commute, this reduces to
\begin{equation}
r\lambda_{\max}(D)-\operatorname{tr}D>\fro{V_0R_\perp}^{\,2}.
\label{eq:fast-beats-muon-commuting}
\end{equation}
The spread of the restricted inverse metric can outweigh the cost outside the gradient row space. Indeed, \(V_0=P T^{-1} S R^\top\Sigma^{-1}\) and \(V_0 G^\top=P T P^\top\). Thus the ratio in \eqref{eq:zyh} is \(1/\fro{V_0}\) on every identifiable direction. Muon \(U_{\mathrm M}=P R^\top/\sqrt r\) instead gives \(U_{\mathrm M}G^\top=P S P^\top/\sqrt r\). The smallest generalized eigenvalue of \(S/\sqrt r\) against \(T\) is
\[
Z_{\mathrm{YH}}(U_{\mathrm M})
=\frac{1}{\sqrt r\,\lambda_{\max}(S^{-1/2}T S^{-1/2})},
\qquad
Z_{\mathrm{YH}}(U_{\rm fast})=\frac1{\fro{V_0}}.
\]
Both responses are positive on the shared signal support and vanish on its complement. Comparing these two values proves \eqref{eq:fast-beats-muon}.

For the Frobenius cost, complete \(R\) with an orthonormal basis \(R_\perp\), and write \(E=R^\top\Sigma^{-1}R_\perp\). The identity \(T^2=SDS\) gives
\[
V_0 R=P T S^{-1},\qquad V_0R_\perp=P T^{-1}S E,
\qquad
\fro{V_0}^{\,2}=\operatorname{tr}D+\operatorname{tr}(D^{-1}EE^\top).
\]
The second term is \(\fro{V_0R_\perp}^{\,2}\). If \(S\) and \(D\) commute, \(T=SD^{1/2}\) and \(\lambda_{\max}(S^{-1/2}T S^{-1/2})=\sqrt{\lambda_{\max}(D)}\). Squaring \eqref{eq:fast-beats-muon} yields \eqref{eq:fast-beats-muon-commuting}.

\paragraph{Strict improvement with a suboptimal fast direction.}
Take
\[
G=[I_2,\ 0],\qquad
\Sigma^{-1}=\begin{pmatrix}4&0&1\\0&1&0\\1&0&1\end{pmatrix}.
\]
Then \(S=I_2\), \(T=\operatorname{diag}(2,1)\), and \(V_0=[T,\ (1/2,0)^\top]\). The Sylvester solution gives the minimum-norm reference \([T,\ 0]\). The three scores are
\[
Z_{\mathrm{YH}}(U_{\mathrm M})=\frac1{\sqrt8}
< Z_{\mathrm{YH}}(U_{\rm fast})=\frac2{\sqrt{21}}
< Z_{\mathrm{YH}}(U_\star)=\frac1{\sqrt5}.
\]

\paragraph{Reversal of the fast-update ordering.}
Take \(G=(1,0)\) and \(\Sigma^{-1}=\begin{psmallmatrix}1&1/2\\1/2&1\end{psmallmatrix}\). There is one signal mode, with \(T=1\). The fast reference is \((1,1/2)\), so \(Z_{\mathrm{YH}}(U_{\rm fast})=2/\sqrt5\), below \(Z_{\mathrm{YH}}(U_{\mathrm M})=1\). A reversal can also occur with full-rank square matrices. Let \(G=S=\operatorname{diag}(16,1)\), choose \(T=\begin{psmallmatrix}32&4\\4&2\end{psmallmatrix}\), and set \(\Sigma^{-1}=S^{-1}T^2S^{-1}\succ0\). Then \(S^{-1/2}T S^{-1/2}\) has largest eigenvalue \(3\), and \(V_0=TS^{-1}\) has squared Frobenius norm \(385/16\). The scores are \(4/\sqrt{385}\) for the fast direction and \(1/\sqrt{18}\) for Muon.

\paragraph{Numerical support in the checkpoint comparisons.}
For a gradient of shape \(m\times n\), we use FP64 and retain the singular values above \(\max(m,n)\varepsilon_{\rm mach}s_1\), where \(\varepsilon_{\rm mach}\) is machine epsilon and \(s_1\) is the largest singular value. We use the same support for both updates. The deep-chain audit uses full-batch gradients and input second moments from the shared step-6,000 Muon checkpoint. The TinyGPT audit uses frozen raw gradients and uncentered input second moments averaged over eight batches at two archived Muon checkpoints from separate runs. Both use the input metric defined above. We obtain \(T\) from the singular values and left singular vectors of \(S R^\top\Sigma^{-1/2}\) and evaluate \eqref{eq:fast-beats-muon} directly.

\paragraph{How often does the fast formula give a higher floor on these states?}
We evaluate \eqref{eq:fast-beats-muon} at \(\delta=0\) using a common input metric, and the same numerical gradient support for both updates. It holds in every tested instance at the deep-chain Muon checkpoint with \(\epsilon=.005\). The smallest and median ratios of the fast floor to Muon's are \(1.034\) and \(1.867\), respectively. For 12 frozen gradient and input-moment pairs from two trained TinyGPT checkpoints, it holds in \(32\) of \(36\) comparisons over three values of \(\epsilon\): \(12/12\) at \(\epsilon=.025\) and \(10/12\) at each of \(.010\) and \(.005\). The corresponding median ratios are \(1.286\), \(1.330\), and \(1.359\). These are comparisons of exact matrix formulas evaluated in FP64 on the sampled training states.

\subsection{SVD-Free Implementation Details}
\label{app:fast-implementation}
\begin{algorithm}[!htbp]
\caption{Fast YHO at step length \(\eta\)}
\label{alg:fast-yho}
\small
For applied RMS \(r_t\) on an \(m\times n\) weight use \(\eta=r_t\sqrt{mn}\). For \(G=0\), leave \(W\) unchanged. Otherwise take a factor \(L\) with \(LL^\top=\Sigma^{-1}\) and set \(A=GL\). Compute
\[
P=\begin{cases}
\pol_{\rm supp}(A), & \delta=0,\\
(AA^\top+\delta^2 I)^{-1/2}A,& \delta>0.
\end{cases}
\]
Set \(V=PL^\top\) and \(W\gets W-\eta V/\fro{V}\). At zero scale we approximate the polar with five Newton--Schulz steps. The factor can come from an inverse square root or a Cholesky solve.
\end{algorithm}

At zero scale, the short 1.34B comparisons freeze a symmetric inverse square root of the input metric. The longer run also tests periodic refreshes (Appendix~\ref{app:chain-readouts}). The 4B run periodically refreshes \(L=R_\Sigma^{-\top}\) from a Cholesky decomposition \(\Sigma=R_\Sigma R_\Sigma^\top\). Both use Muon's five-step Newton--Schulz polar iteration on \(A=GL\) \citep{jordan2024muon}.

For \(\delta>0\), the implementation evaluates the same update through the inverse action \(M=G\Sigma^{-1}\) and the regularized inverse square-root action on \(M\) in \eqref{eq:fast-update}. It uses a geometric iteration for the inverse action and coupled Newton--Schulz for the inverse square root \citep{higham1997stable}. The identity \((MG^\top)M=M(G^\top M)\) lets tall weight matrices use the smaller input-side matrix. We set \(\delta^2=\delta_{\rm run}^2\fro{C}\), so the reported \(\delta_{\rm run}\) is dimensionless. At matched update budgets, Appendix~\ref{sec:transformer-check} compares the positive-\(\delta\) implementation with Muon on TinyGPT. Sections~\ref{sec:qwen-plateau} and~\ref{sec:4b-run} compare the zero-\(\delta\) implementation with Muon in the 1.34B continuation and 4B training experiments.

\subsection{Examples of Directional Allocation}
\label{app:feature-allocation-examples}

\paragraph{Example. A larger total decrease can leave an axis uncovered.}
For example, take \(G=\left(\begin{smallmatrix}2&1\\1&2\end{smallmatrix}\right)\) and the weak output axis \(h=(1,-1)^\top/\sqrt{2}\), for which \(G^\top h=h\). At unit Frobenius norm, entrywise Sign gives \(U_{\rm S}=\tfrac12\left(\begin{smallmatrix}1&1\\1&1\end{smallmatrix}\right)\), and exact Muon gives \(U_{\rm M}=I/\sqrt{2}\). Sign achieves the larger total first-order decrease, \(3\) versus \(2\sqrt{2}\). On the difference between the two outputs, however, \(D_h(U_{\rm S})=0\) and \(D_h(U_{\rm M})=1/\sqrt{2}\). Express the same gradient in its eigenbasis and it becomes \(\operatorname{diag}(3,1)\), where Sign and Muon coincide. This dependence on the choice of coordinates motivates evaluating an update on every identifiable output axis.

\paragraph{Example. Changing the allocation can raise the floor.}
Take \(G=\operatorname{diag}(2,1)\), \(\Sigma=\operatorname{diag}(1,1/4)\). Here \(C=4I\), and \(U_\star=\operatorname{diag}(1,2)/\sqrt5\) raises the signed floor by a factor of \(2\sqrt{2/5}\) relative to \(I/\sqrt2\), at the same budget and on the same reference.

\section{Discrete Valley Dynamics and Output Motion}
\label{app:toy-properties}
\paragraph{Proof of Proposition~\ref{prop:valley-loss-rate}.}
Apply each landscape function to each scaled output, then average. Reflection of the first coordinate exchanges the samples. Differentiating gives \(G=L_x e_1p_-^\top+L_z e_2p_+^\top\). The two rank-one matrices have orthonormal left and right factors. Thus both algorithms preserve the slice and \(\fro G^2=L_x^2+L_z^2\). At the start the two gradient coordinate pairs are \((1,b)/q^2\) and \((1,b)\), respectively. Positive rescaling leaves both updates invariant.

On the cone the initial radius is \(aq=\eta/2\). Normalized SGD moves to the antipode. Exact Muon subtracts \(d=\eta/\sqrt2\) from both coordinates relative to the apex. Both signs reverse since \(0<ba<a<d\). Each method therefore undoes its first step on the second. The raw gradient norm is \(1/q\) away from the apex.

In the valley before the end, \(G\) has coordinates \((\operatorname{sign}x,b)\). Normalized SGD alternates between \(x=\pm a\) and subtracts \(\eta b/q\) from \(z\) each step. Muon alternates between \(a\) and \(a-d\) and subtracts \(d\) from \(z\). Both avoid the crease at sampled states. Thus the transverse loss repeats after two steps, and the decreases are twice the respective advances times \(b\). The ratio grows as the floor becomes gentler even though both absolute gains shrink. For any fixed observation horizon one can take \(D\) large enough to keep both trajectories on this segment. Figure~\ref{fig:valley} compares the flatness of the SGD traces, whose starting levels differ.

\paragraph{A smooth valley without stationary points.}\label{app:smooth}
What can cancellation alone cost? Hold the downhill slope constant so that progress cannot exhaust it. In the convex valley \(L(x,z)=\kappa x^2/2+bz\) with \(\kappa,b>0\), the gradient never vanishes. Gradient flow gives \(x(t)=x(0)e^{-\kappa t}\) across the valley. Normalized SGD with step length \(\eta\) gives
\begin{equation}
\begin{aligned}
x_{t+1}&=x_t\left(1-\frac{\eta\kappa}{\sqrt{\kappa^2x_t^2+b^2}}\right),\\
z_{t+1}&=z_t-\frac{\eta b}{\sqrt{\kappa^2x_t^2+b^2}}.
\end{aligned}
\end{equation}
For \(\eta\kappa>2b\) and \(x_0^2=\eta^2/4-b^2/\kappa^2\), each step reverses \(x_t\) and decreases \(z_t\) by \(2b/\kappa\). The transverse axis spans the CS on each round trip, and the downhill axis spans the PS. These roles describe motion over a window and can change along a path. Each step lowers loss by \(2b^2/\kappa\), which can be arbitrarily small at fixed \(\|\nabla L\|_2=\eta\kappa/2\). Here \(b\) can approach zero with \(\eta,\kappa\) fixed. An open set of starts approaches this transverse cycle (Appendix~\ref{app:toy-properties}).

\paragraph{A smooth two-sample comparison.}

Here we use two inputs \(x_i=e_i\) and a shared \(2\times2\) matrix \(W\). Both samples have loss \(f(y)=\kappa(h_\perp^\top y)^2/2+(b/\sqrt{2})h_\parallel^\top y\), with orthonormal transverse and downhill axes \(h_\perp,h_\parallel\). Set \(p_\pm=(e_1\pm e_2)/\sqrt{2}\). On \(W=xh_\perp p_-^\top+zh_\parallel p_+^\top\) their summed loss is \(L(x,z)\).
The two basis matrices are orthonormal, so distances in the \((x,z)\) plane are Frobenius distances in weight space. The gradient of the summed loss is
\[
G=\kappa x h_\perp p_-^\top+b h_\parallel p_+^\top .
\]
Normalized SGD allocates its step in proportion to \(\kappa|x|\) and \(b\). For \(x\ne0\), exact Muon uses the normalized polar factor of \(G\), giving both equal length~\citep{jordan2024muon}.

\noindent\begin{minipage}{\linewidth}
\begin{proposition}[Muon versus normalized SGD in a constant-slope valley]
\label{prop:smooth}
Use exact full-batch gradients, zero momentum, and applied Frobenius step length \(\eta\) for both methods. If \(\eta\kappa>2b\), start both methods at \(x=\sqrt{\eta^2/4-b^2/\kappa^2}\) and any common \(z\). Over every two updates their loss decreases by
\[
L_t-L_{t+2}
=
\begin{cases}
4b^2/\kappa & \text{for normalized SGD},\\
\sqrt{2}\eta b & \text{for exact Muon}.
\end{cases}
\]
Muon therefore decreases loss \(\eta\kappa/(2\sqrt{2}\,b)\) times as fast, with a strict advantage when \(\eta\kappa>2\sqrt{2}\,b\). For sufficiently small \(b/(\eta\kappa)>0\), there also exist common starts at which SGD wins the first step and Muon has lower loss at every sufficiently late step in the constant-slope region.
\end{proposition}\end{minipage}

\paragraph{Transverse two-cycle.}
Since \(\partial_z L=b>0\), the valley has no stationary point. Gradient flow preserves the sign of \(x\) because \(\dot x=-\kappa x\). In Appendix~\ref{app:smooth}, let \(a^2=\eta^2/4-b^2/\kappa^2>0\). At \(x=\pm a\) the gradient norm is \(\eta\kappa/2\). Substitution gives \(x_{t+1}=-x_t\) and \(z_{t+1}-z_t=-2b/\kappa\) at either point. Thus over every even window the transverse displacement cancels, the net displacement per step is \(2b/\kappa\), and the loss decreases by \(2b^2/\kappa\) per step. The path length per step is \(\eta\). For the transverse map \(f\), set \(r=2b/(\eta\kappa)\). Differentiation gives \(f'(\pm a)=1-2r^2\). Since \(0<r<1\), the two-step map has derivative \((1-2r^2)^2<1\) at either point. Both points are locally attracting under the two-step map.

\paragraph{Changing the step length on the transverse cycle.}
Let \(\eta_c=2b/\kappa\). On the transverse cycle in Appendix~\ref{app:smooth}, replacing \(\eta\) by \(r\eta\), \(0<r<1\), lowers the wall loss on the first step by \(2\kappa x_t^2r(1-r)\) and reduces the displacement along the valley on that step from \(\eta_c\) to \(r\eta_c\). If the new step remains above \(\eta_c\), its two-cycle has the original downhill speed. Below \(\eta_c\), transverse motion decays and the downhill speed approaches the new step length. In the constant-slope region, the original cycle takes \(\lceil\kappa\Delta L/(2b^2)\rceil\) updates to reduce loss by \(\Delta L>0\).

\paragraph{Proof of Proposition~\ref{prop:smooth}.}
\label{app:valley-loss-rate}
On the stated slice, the full matrix gradient is
\[
G=\kappa x\, h_\perp p_-^\top+b\,h_\parallel p_+^\top .
\]
The two rank-one terms have orthogonal left and right directions. Both updates preserve the slice. The normalized SGD coordinates therefore follow the recurrence in Appendix~\ref{app:smooth}. At \(x=\pm a\), where \(a=\sqrt{\eta^2/4-b^2/\kappa^2}\), SGD flips the sign of \(x\) and advances \(2b/\kappa\) downhill per step. For \(x\ne0\), taking the polar factor gives the Muon recurrence
\[
x_{t+1}=x_t-d\,\operatorname{sgn}(x_t),\qquad
z_{t+1}=z_t-d,\qquad d=\eta/\sqrt{2}.
\]
Since \(0<a<d\), Muon's transverse coordinates alternate between \(a\) and \(a-d\). In each method the wall term \(\kappa x_t^2/2\) is unchanged over two consecutive steps. The loss decrease over such a pair is \(b\) times the downhill distance, giving the claimed rates.

For the early-to-late reversal, let \(F_b(x)\) be the normalized SGD transverse map. Choose \(x_0>0\) with \(F_b(x_0)=a\). For small positive \(b\), such a preimage exists near \(3\eta/2\), by the implicit function theorem applied at \(b=0\), where \(F_0(x)=x-\eta\) for \(x>0\). Thus \(2d<x_0<3d\) for sufficiently small \(b>0\). After one step, SGD has transverse magnitude \(a\), which tends to \(\eta/2\) as \(b\downarrow0\). Muon's first-step magnitude tends to \((3/2-1/\sqrt{2})\eta>\eta/2\). The change in either branch's longitudinal loss goes to zero with \(b\), since the step length is \(\eta\). Therefore SGD has strictly lower loss after the first step for sufficiently small positive \(b\). SGD enters its transverse cycle after that step and Muon enters its cycle after the second step, at transverse coordinate \(x_0-2d\). Thereafter the wall costs are periodic and Muon's larger downhill loss decrease makes its loss smaller on both parities after finitely many steps. The calculation applies within the constant-slope region. A smooth floor can cap the loss farther downhill while preserving any specified finite portion of these trajectories inside the region.

\paragraph{Muon coverage under isotropic inputs.}
For \(\Sigma_x=\gamma I\) with \(\gamma>0\) and full row rank \(G\), exact Muon maximizes the least squared RMS motion per unit step over output axes. Indeed, \(\operatorname{tr}(U\Sigma_x U^\top)=\gamma\) for \(\fro{U}=1\), so the least eigenvalue is at most \(\gamma/m\). Full row rank gives \(\pol(G)\pol(G)^\top=I_m\), so Muon attains the bound with \(U_{\mathrm M}\Sigma_x U_{\mathrm M}^\top=(\gamma/m)I_m\).

\paragraph{A numerical instance of Proposition~\ref{prop:smooth}.}
For \(\kappa=80\), \(\eta=.05\), and per-sample slope \(b/\sqrt{2}=.01\), the two-step loss-rate ratio is \(100\). This holds the slope constant at the central slope of the stiff valley shown in Figure~\ref{fig:stiff}(a,b) and uses the same wall stiffness.

\subsection{Loss Reduction When the Downhill Feature Lies between Singular Directions}
\label{app:oblique-valley}

\begin{proposition}[Faster descent between the singular directions]
\label{prop:oblique-valley}
Use the same two inputs, smooth loss, and zero-momentum updates as in Proposition~\ref{prop:smooth}. Take \(\kappa=1\), \(b=1/4\), \(\eta=\sqrt{2}\), and start both methods at \(W_0=\left(\begin{smallmatrix}\sqrt{3}/4&1/2\\0&0\end{smallmatrix}\right)\) in the stated bases. At every finite iterate of either method, the downhill axis lies strictly between the gradient's left singular lines. The first two Muon gradients have no common left singular basis. Writing \(\Delta_2 L_t=L(W_t)-L(W_{t+2})\), for every \(t\ge0\),
\[
 \Delta_2 L_t^{\rm SGD}=\tfrac14,\qquad
 \frac{\Delta_2 L_t^{\rm Muon}}{\Delta_2 L_t^{\rm SGD}}>\sqrt{3},
\]
with first-window ratio \(2(\sqrt{3}+\sqrt{5-2\sqrt{3}}-2)\approx 1.943\).
\end{proposition}

\paragraph{Proof of Proposition~\ref{prop:oblique-valley}.}
In the bases used in the proposition, write \(W=\left(\begin{smallmatrix}u&v\\z&w\end{smallmatrix}\right)\). The mean and difference of the two transverse offsets are proportional to \(u\) and \(v\), respectively. The coordinate \(z=h_\parallel^\top Wp_+\) measures the mean along-valley position in the same units as \(u\). Let \(c=b/\kappa\), \(d=\eta/\sqrt{2}\). Summing the two sample losses gives
\[
 L(W)=\tfrac{\kappa}{2}(u^2+v^2)+bz,\qquad
 G=\kappa\begin{pmatrix}u&v\\c&0\end{pmatrix},\qquad
 GG^\top=\kappa^2\begin{pmatrix}u^2+v^2&cu\\cu&c^2\end{pmatrix}.
\]
The fixed downhill line is the second output axis. Whenever \(u\ne0\), the displayed off-diagonal entry excludes that line from both eigendirections of \(GG^\top\). For normalized SGD the initial identity \(u_0^2+v_0^2+c^2=\eta^2/4\) makes the update send \((u,v)\) to \((-u,-v)\) and \(z\) to \(z-2c\). This holds on every update, giving a two-step decrease of \(4bc=1/4\).

For exact Muon set \(R=\sqrt{u^2+(|v|+c)^2}\) and \(s=(|v|+c)/R\). For \(v\ne0\), direct multiplication gives the orthogonal polar factor
\[
 O=\frac{1}{R}\begin{pmatrix}
 u&\operatorname{sgn}(v)(|v|+c)\\
 |v|+c&-\operatorname{sgn}(v)u
 \end{pmatrix}.
\]
Indeed \(O^\top O=I\) and \(GO^\top\) is symmetric positive definite. Since \(\fro{O}=\sqrt{2}\), the step is \(W'=W-dO\). In particular \(z'=z-ds\). The squared norm of the first row of \(O\) is one, so expanding the quadratic part of \(L\) gives the exact decrease \(L(W)-L(W')=\kappa d(R-d/2)\).

Initially \(d=1\), \(c=1/4\), \(R_0=\sqrt{3}/2\), and \(s_0=\sqrt{3}/2\). We show that \(2c<R<d\), \(u\ne0\), and \(v\ne0\) persist on every finite update. Put \(A=d-R>0\). The polar step sends \(u\) to \(-Au/R\) and flips the sign of \(v\), with \(|v'|=A s+c\). Hence
\[
 R'=\sqrt{A^2+4cAs+4c^2},\qquad
 s'=\frac{As+2c}{R'}.
\]
Since \(0<s<1\), we have \(2c<R'<A+2c<d\) and \(s'>s\). This proves the induction and hence the asserted nonalignment. Since \(|v_0|>c\) and \(|v_{t+1}|=As_t+c>c\), the first diagonal entry of \(G_tG_t^\top\) always exceeds the second. The leading left singular line therefore makes a nonzero signed angle in \((-\pi/4,\pi/4)\) with the transverse axis, whose sign is the sign of \(u_t\). As \(u_t\) flips sign, the left singular basis changes on every update. Also \(R'>A+2cs\), since the difference of the squares is \(4c^2(1-s^2)>0\). Adding the two consecutive one-step loss decreases now gives
\[
 \Delta_2 L_t^{\rm Muon}=\kappa d(R'-A)>2bd\,s_t\ge2bd\,s_0 .
\]
Dividing by \(4bc\) gives the strict loss-ratio bound \(\sqrt{3}\). The progress retained along the valley is also explicit. On each individual step Muon lowers \(z\) by \(ds_t\ge\sqrt{3}/2\), while normalized SGD lowers it by \(2c=1/2\). Substitution of \(R_1=\sqrt{5-2\sqrt{3}}/2\) gives the first-window ratio in the proposition. The first Muon update has \(u_1=(\sqrt{3}-2)/4\) and \(v_1=(1-\sqrt{3})/2\). With \(K_t=G_tG_t^\top\), these values give \((K_0K_1-K_1K_0)_{12}=(3-2\sqrt{3})/32\ne0\), excluding a shared eigenbasis. The leading axes make signed angles \(+15^\circ\) and approximately \(-11.90^\circ\) with the transverse axis.

The same bound applies to a family of oblique starts. Fix \(d,\kappa\) and \(0<\theta<\pi/2\). Choose \((u_0,v_0)=\sqrt{\eta^2/4-c^2}(\cos\theta,\sin\theta)\). As \(b\downarrow0\), \(R_0\to\eta/2<d\) and \(s_0\to\sin\theta>0\). Thus \(2c<R_0<d\) for sufficiently small \(b>0\), and the two-step advantage is greater than \(d s_0/(2c)\) on every window. This ratio can grow without bound. For a uniformly positive angular gap, the following example gives a fixed loss ratio.

At the common start, the downhill direction is \(15^\circ\) from the nearest left singular line. After one Muon step the singular frame has turned by about \(26.9^\circ\), while the physical downhill direction is unchanged. The angle can shrink later. A separate two-sample example makes the distinction explicit. With the same loss for both samples, the downhill direction stays \(30.13^\circ\) from the nearest left singular line at every step, yet exact Muon reduces loss \(13.1\%\) more than normalized SGD on every two-step window of equal step lengths. A downhill feature can therefore benefit from spectral reweighting even when it coincides with no individual singular direction (Appendix~\ref{app:oblique-valley}).

\paragraph{A fixed angular separation at every step.}
Take five equally weighted inputs \(e_i\) in \(\mathbb R^5\), each with the same two-output loss \(f(y)=2|y_1|+y_2\), and use the sum of the five losses. The input second moment is \(I_5/5\). Write \(\mathbf{1}\in\mathbb R^5\) for the all-ones vector and \(a=(1,1,1,1,-1)^\top\). Start both methods with first weight row \(\eta a^\top/10\) and second row zero. On these faces the gradient and its output Gram matrix are
\[
 G=\begin{pmatrix}2a^\top\\ \mathbf{1}^\top\end{pmatrix},
 \qquad GG^\top=\begin{pmatrix}20&6\\6&5\end{pmatrix}.
\]
The unit directions are \(U_{\rm SGD}=G/5\) and
\[
 U_{\rm M}=\frac{(GG^\top)^{-1/2}G}{\sqrt{2}}
 =\frac{1}{8\sqrt{82}}\begin{pmatrix}
 26a^\top-6\mathbf{1}^\top\\ 28\mathbf{1}^\top-12a^\top
 \end{pmatrix}.
\]
For both updates the first row has signs \(a\) and every entry has magnitude greater than \(1/5\). One step flips all five wall signs. The new gradient is \(\operatorname{diag}(-1,1)G\), which reflects both update directions in the same way. The second step restores the initial transverse coordinates exactly, while the downhill displacement repeats. Both trajectories therefore alternate between Gram matrices with diagonals \(20,5\) and off-diagonals \(+6,-6\). The downhill line stays at angle \(\tfrac12\arctan(12/15)\approx19.33^\circ\) from the nearest left singular line. The sum of the downhill displacements per step is \(\eta\) for normalized SGD and \(13\eta/\sqrt{82}\) for Muon, giving the claimed ratio on every two-step window. One can round \(|y_1|\) smoothly within \(|y_1|<\eta/20\) by convolution with an even smooth probability density supported there. Every visited transverse coordinate has magnitude at least \(\eta/10\), so both the gradients and the measured losses agree with the displayed construction.

\paragraph{A shared planar valley with two inputs.}
Take \(x_1=e_1,\ x_2=e_2/2\), the same loss \(f(y)=7|y_1|/5+y_2\) for both samples, and \(L(W)=\sum_i f(Wx_i)\). Use unit Frobenius steps, zero momentum, and the common start \(W_0=\left(\begin{smallmatrix}1/10&-1/10\\0&0\end{smallmatrix}\right)\). The initial gradient is \(G=\left(\begin{smallmatrix}14&-7\\10&5\end{smallmatrix}\right)/10\). The normalized SGD direction is \(10G/\sqrt{370}\), and the normalized polar direction is \(\left(\begin{smallmatrix}19&-17\\17&19\end{smallmatrix}\right)/\sqrt{1300}\). Each step flips both wall signs. This reflects the first gradient row and the first row of either update, so the next step restores the transverse coordinates. The downhill feature \(y_2\) makes angle \(\tfrac12\arctan(7/4)\) with the nearest left singular line on both faces, by diagonalizing \(GG^\top\). Summing the two samples' downhill displacements gives the exact two-step losses removed, \(25/\sqrt{370}\) for normalized SGD and \(53/\sqrt{1300}\) for Muon. Their ratio is \(1.131006\) on every window.

Keeping exactly the same \(f,W_0\), sample weights and step length, change only the inputs to \(x_1=(7/8,3/32)^\top,\ x_2=(1/8,21/32)^\top\). The initial gradient is \(\left(\begin{smallmatrix}84&-63\\80&60\end{smallmatrix}\right)/80\). Its unit SGD direction is this integer matrix divided by \(145\), and the unit Muon direction is \(\left(\begin{smallmatrix}144&-143\\143&144\end{smallmatrix}\right)/D\), where \(D=\sqrt{2(144^2+143^2)}\). Multiplying either update by the two inputs shows that both first coordinates cross the floor. As above, reflecting the first row restores the transverse coordinates after two steps, so this calculation repeats on every face. The nearest singular line is now at \(\tfrac12\arctan(1176/205)=40.056^\circ\) (rounded). The two-step loss decreases are \(250/145\) for normalized SGD and \(502/D\) for Muon, a ratio of \(1.01449\). Both examples admit a common smooth rounding of the absolute value near zero that leaves every visited point unchanged.

\paragraph{Sharp gain on the reflected faces at a \(30^\circ\) separation.}
Suppose both trajectories alternate between a common full-rank gradient \(G\) and its reflection in the transverse row, returning to their respective wall losses every two steps. Let \(r=\sigma_2/\sigma_1\), and let \(p\) be the squared projection of the downhill unit axis onto the leading left singular line. The longitudinal decreases of the unit polar and gradient steps are the downhill diagonal entries of \((GG^\top)^{1/2}/\sqrt{2}\) and \(GG^\top/\|G\|_F\), respectively. Their ratio, also the two-step actual loss ratio, is
\[
 R(p,r)=\sqrt{(1+r^2)/2}\,\frac{p+(1-p)r}{p+(1-p)r^2}.
\]
A gap of at least \(30^\circ\) to both lines gives \(1/4\le p\le 3/4\). For \(0<r<1\) the ratio decreases with \(p\). At \(p=1/4\), its derivative in \(r\) has the sign of \(3-5r-3r^2-3r^3\), whose unique positive root is \(r_*=0.43611433\ldots\). The maximum is \(1.13378968\ldots\). It is attained with the same sample loss and starting weights as above. Set \(u=(\sqrt{3}/2,-r_*/2)^\top,\ g=(1/2,\sqrt{3}r_*/2)^\top\) and \(x_{1,2}=(g\pm 5u/7)/2\). The initial gradient rows are \(u^\top,g^\top\), giving the stated spectrum and angle. Both methods reverse the two wall signs on the first update (the new transverse coordinates have signs \(-,+\)); row reflection then makes the cycle repeat. This bound concerns a common pair of reflected gradients.

\paragraph{The limit at \(45^\circ\) in a shared constant-slope valley.}
For a common sample loss \(f(y)=\phi(y_1)+b y_2\), the second gradient row is the same vector \(g^\top=b\sum_i x_i^\top\) at every iterate. Suppose the gradients have full row rank, \(g\ne0\), and the downhill axis bisects the two distinct left singular lines on the normalized SGD trajectory. The diagonals of \(GG^\top\) are then equal, so \(\|G\|_F=\sqrt{2}\|g\|_2\). A unit SGD step therefore reduces the longitudinal loss by \(\|g\|_2/\sqrt{2}\). Every unit-Frobenius polar step has second-row norm \(1/\sqrt{2}\), so Cauchy--Schwarz bounds its longitudinal decrease by the same value, even along a different trajectory. On any window that restores both methods' respective wall losses, exact Muon consequently cannot remove strictly more total loss at this angle.

\subsection{Nonlinear Two-Sample Valleys}
\label{app:nonlinear-valleys}

We train a shared \(2\times2\) matrix on two fixed inputs \(x_1=e_1\) and \(x_2=e_2\), with loss \(L(W)=f(Wx_1)+f(Wx_2)\). Write \(s=(h_1+h_2)/\sqrt2\) for the along-valley feature coordinate and \(u=(h_1-h_2)/\sqrt2\) for the transverse coordinate. The stiff valley has quadratic walls and a downhill region that levels off at \(s=-1.45\):
\[
  f(h)=40u^2+0.01\tan\!\bigl(\operatorname{clip}(s,-1.45,1.45)\bigr).
\]
The elementwise-sign comparator uses the sign direction of signSGD \citep{bernstein2018signsgd}, with the same Frobenius step size as the other methods. Normalized SGD and the sign comparator lower the loss faster at first. Under Muon the second sample initially moves toward larger \(s\), then reverses along the floor. Between steps 50 and 250, the second sample advances \(0.053\) along the valley under SGD and \(2.70\) under exact Muon. Muon's two samples reach the low region at steps 58 and 134. Its mean loss above the minimum over the last 50 steps is \(0.0211\), versus \(0.1908\) for normalized SGD.

\begin{figure}[htbp]
\centering
\includegraphics[width=.86\linewidth]{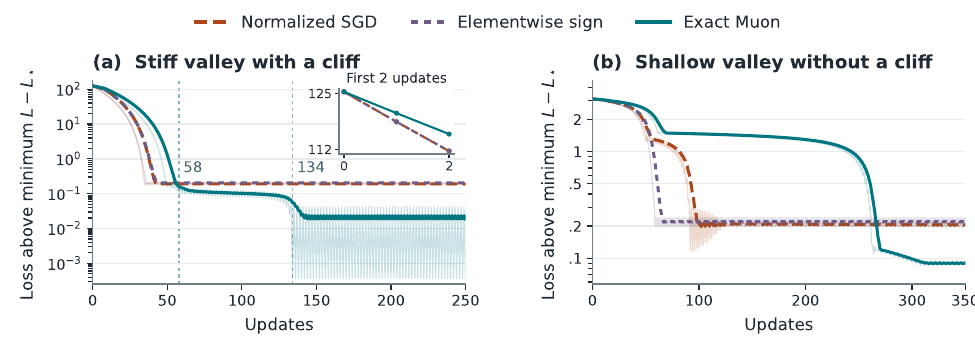}
\caption{Loss above the minimum at equal step length on the two nonlinear valleys. Faint lines give actual losses; thicker lines show trailing means of up to nine readings. Vertical lines mark each Muon sample's first crossing of \(s=-1.45\) in the stiff valley.}
\label{fig:valley-loss-traces}
\end{figure}

We also test a V-shaped valley with a shallow floor and no cliff, \(f(h)=0.15|u|+1.2(1-e^{-|u|/0.35})+ 0.03\sqrt{(s+1.6)^2+0.04^2}\). Muon eventually overtakes both alternatives on this landscape as well (Figure~\ref{fig:valley-loss-traces}). In a symmetric V-shaped example, the elementwise-sign limit of Adam leaves the downhill coordinates exactly fixed despite a full-rank gradient, and the updates enter a transverse two-cycle (Appendix~\ref{app:sign-valley}). Section~\ref{sec:evidence} tests the reversal in a high-dimensional chain.

\begin{figure}[htbp]
\centering
\includegraphics[width=\linewidth,trim=0 178bp 0 0,clip]{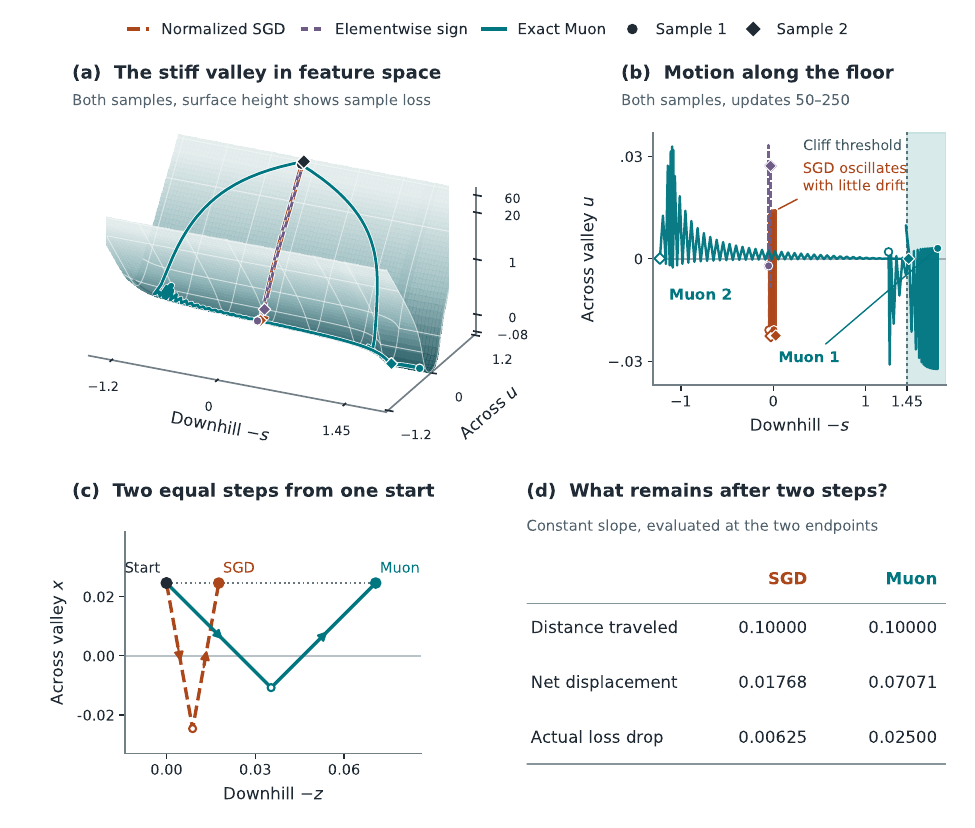}
\caption{Two samples in the stiff valley, shown by circles and diamonds. In panel (a), black marks the starts and the across-valley and height axes use inverse hyperbolic sines with scales 0.065 and 0.06 and ticks in original units. In panel (b), open and filled markers indicate updates 50 and 250.}
\label{fig:stiff}
\end{figure}

\subsection{Exact Loss of Downhill Motion for the Elementwise-Sign Update}
\label{app:sign-valley}

Take the two inputs \(e_1,e_2\) and write \(h_\parallel=(1,1)^\top/\sqrt{2}\), \(h_\perp=(1,-1)^\top/\sqrt{2}\). The symmetric V-shaped example uses
\[
f(y)=|y_1-y_2|+0.01\tan\!\bigl(\operatorname{clip}
          (h_\parallel^\top y,-1.45,1.45)\bigr),
\qquad
L(W)=f(We_1)+f(We_2).
\]
Initialize sample \(i\) at \(y_i=u_i h_\perp+s_i h_\parallel\) with \((u_1,u_2)=(2,2.1)\) and \((s_1,s_2)=(.05,.03)\). The update uses the normalized elementwise sign of the current gradient, obtained from the Adam direction at \(\beta_1=\beta_2=\varepsilon_{\mathrm A}=0\), with applied Frobenius step length \(\eta=.05\). Here \(\varepsilon_{\mathrm A}\) is Adam's denominator offset.

At \(u_i\ne0\) and \(|s_i|<1.45\), the gradient on sample \(i\) is
\[
g_i=(\sigma_i+c_i,-\sigma_i+c_i)^\top,\qquad
\sigma_i=\operatorname{sgn}(u_i),\qquad
c_i=\frac{0.01}{\sqrt{2}\cos^2 s_i}.
\]
At the initial \(s_i\), both \(c_i\) are strictly between zero and one. Thus \(\operatorname{sign}(g_i)=(\sigma_i,-\sigma_i)^\top\). Since \(G=[g_1,g_2]\), the Frobenius norm of \(\operatorname{sign}(G)\) is \(2\), and the two feature coordinates obey
\[
s_i^+=s_i,\qquad u_i^+=u_i-\frac{\eta}{\sqrt{2}}\operatorname{sgn}(u_i).
\]
This preserves the \(c_i\). Neither \(u_i\) can hit zero, as the ratios of their initial values to \(\eta/\sqrt{2}\) are \(40\sqrt{2}\) and \(42\sqrt{2}\). The gradient remains full rank since \(\det G=2(\sigma_1c_2-\sigma_2c_1)\ne0\) for all choices of the two signs, using \(c_1\ne c_2\). Each \(u_i\) eventually alternates between a positive remainder and that remainder minus \(\eta/\sqrt{2}\). The weights keep moving across the valley, the loss repeats every two steps, and both downhill coordinates stay fixed even though \(h_\parallel^\top g_i=\sqrt{2}c_i>0\) for both samples.

\subsection{Which Weight Movements Reach the Outputs?}
At fixed inputs, \(U\) and \(U+K\) produce identical output changes whenever \(KX=0\). If \(X\) has rank \(r\), with input dimension \(n\) and output dimension \(m\), the map \(U\mapsto UX\) has a null space of dimension \(m(n-r)\). For an isotropic unit update the expected squared budget in the observable input span is \(r/n\). Even at full row rank, the scale can vary by direction. For example, \(X=\operatorname{diag}(1,0.2)\) maps a step on the second input axis to one fifth of the corresponding feature displacement on the first axis.

\subsection{Why Deep Compositions Can Create the Geometry}
\label{sec:chain-geometry}

In an \(L\)-layer linear network, hold all layers except \(W_\ell\) fixed, and let \(P_\ell=W_L\cdots W_{\ell+1}\) be the downstream product and \(X_\ell\) the layer inputs. A perturbation \(E\) of \(W_\ell\) changes predictions by \(P_\ell E X_\ell\). Under squared loss normalized by \(1/(2N)\), defining \(J_\ell=(X_\ell^\top\otimes P_\ell)/\sqrt{N}\) yields the layer Hessian block
\begin{equation}
H_{\ell\ell}=J_\ell^\top J_\ell
=\left(X_\ell X_\ell^\top/N\right)\otimes
 \left(P_\ell^\top P_\ell\right).
\label{eq:chaincurvature}
\end{equation}
Positive curvature scales are therefore products of input second-moment eigenvalues and squared downstream singular values. Even with isotropic inputs, a broad spectrum in \(P_\ell\) creates stiff and shallow directions in this slice of the jointly nonconvex loss. Anisotropic inputs can widen the spread. Cross-layer blocks and changing nonlinear activations can also modify the geometry along a training trajectory \citep{singh2021hessian}.

Random-matrix theory gives one mechanism for this separation. When factors are independent square Gaussian matrices of fixed width \(n\ge 2\) with entry variance \(1/n\), their product over \(D\) layers has distinct limiting Lyapunov exponents \(\gamma_1>\cdots>\gamma_n\), so \(D^{-1}\log(\sigma_1/\sigma_n)\to\gamma_1-\gamma_n>0\) almost surely \citep{haninpaouris2021}. By \eqref{eq:chaincurvature}, the curvature ratio at a fixed input eigenvalue grows as the square of this singular-value ratio, whereas products of square orthogonal factors have unit singular values \citep{pennington2017,haninnica2020}.

To see why shallow modes still carry a usable descent signal, let \(r_\ell\) be the scaled output residual and \(J_\ell v_j=\sigma_j u_j\) a positive singular mode. The gradient component along \(v_j\) is \(\sigma_j u_j^\top r_\ell\). If we model the residual as isotropic Gaussian at fixed \(J_\ell\), this component is nonzero almost surely and its RMS is proportional to \(\sigma_j\). At a fixed gradient-descent step size \(\eta_{\mathrm{GD}}\), the local linear factor \(1-\eta_{\mathrm{GD}}\lambda\) sits near \(-1\) at the stiff end (\(\eta_{\mathrm{GD}}\lambda\approx 2\)) and near \(1\) at the shallow end (\(\eta_{\mathrm{GD}}\lambda\ll 1\)). The deep product can therefore supply both stiff directions and shallow directions with a usable signal. Finite steps determine whether motion across the walls cancels, as in the two-step example above. Once the walls limit the step length, the design question is which feature directions the step still serves.

\section{Testing Self-Selection and Descent Allocation in the Deep Chain}
\label{app:hidden-direction}

\begin{figure}[!htbp]\centering
\includegraphics[width=.72\linewidth]{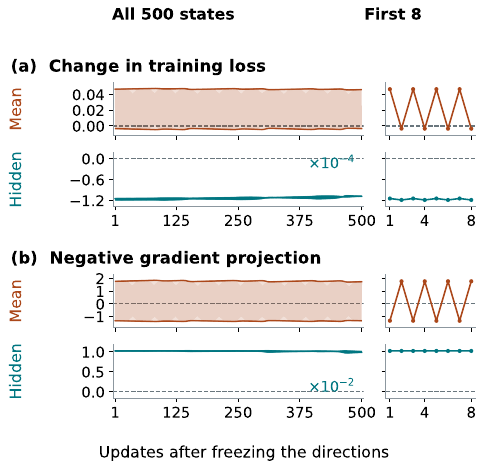}
\caption{Frozen probes at the original RMS on 500 consecutive SGD states. Negative loss changes indicate descent. The right panels enlarge the first eight states.}
\label{fig:hidden-direction}
\end{figure}

For a teacher matrix \(A\) and data \(X\), our objective is \(\|W_{64}\cdots W_1 X-AX\|_F^2/(32\cdot2048)\). In the end-to-end matrix this is a differentiable convex quadratic. Every hidden width equals the input and output dimensions, so Theorem~1 of \citet{laurent2018linear} applies to the unconstrained factors. Taking \(W_1=A\) and \(W_2=\cdots=W_{64}=I\) attains zero. This settles attainability. To measure progress, we first sum the local predictions \(-\sum_\ell\inner{G_{\ell,t}}{\Delta W_{\ell,t}}\) using the actual full-batch update of each layer at state \(t\). For states 6,628 through 7,127 the sum exceeds the initial loss after four steps and reaches about 157 times that loss after 500. We next ask which directions could have delivered an actual decrease at these states.

We replay the full-batch normalized SGD trajectory from its step-6000 checkpoint. We first tried subtracting the component of the mean gradient parallel to the difference between the odd- and even-step means. Fitted on states 6000--6063 and frozen for the next 500 states, that estimate gave a positive descent projection at 308 states and an actual finite-step loss decrease at 114. We used a disjoint, later window to test whether removing the full observed fluctuation space could identify a persistent component.

For each of the 64 weight matrices, let \(g_t\in\mathbb R^{1024}\) be its flattened full-batch gradient at state \(t\), and let \(\bar g\) be its mean over \(t=6564,\ldots,6627\). Form the matrix whose rows are \((g_t-\bar g)^\top\). In FP64 compute its thin SVD and collect in \(V\) the right singular vectors whose singular values exceed \(\sqrt{\varepsilon_{\rm mach}}\) times the largest. The two estimates use exactly the same gradients:
\[
v_{\rm mean}=\bar g,\qquad v_{\rm res}=\bar g-VV^\top\bar g,\qquad
\Delta(v)=-5\times10^{-5}\,\frac{v}{\sqrt{\|v\|_2^2/1024}}.
\]
Concatenate the 64 matrix steps to obtain a single frozen parameter step \(\Delta\) for each method. The two steps have cosine \(0.04515\). Centering 64 observations yields at most 63 independent fluctuation directions per matrix. Projection removes the component of the mean in that observed subspace. By construction, its residual has nearly constant projection on the fitting gradients; persistence on future gradients is an empirical question.

At each archived state \(t=6628,\ldots,7127\), set \(D=\Delta/\|\Delta\|_2\) and record the signed projection \(-\langle \nabla L(W_t),D\rangle\) and the finite decrease \(L(W_t)-L(W_t+\Delta)\) on all 2,048 samples. Both quantities must be strictly positive at every subsequent SGD state for a direction to pass. We discard each probe and advance from \(W_t\) with the original SGD update. Replay reproduced the archived losses throughout the window. This tests whether the same direction remains useful at successive points visited by SGD; repeatedly following that direction would visit a different trajectory.

The mean-gradient probe has a mean descent projection of \(0.22288\), compared with \(0.01017\) for the residual probe. Its projection changes sign at all 499 transitions and its step raises loss by \(0.02155\) on average. The residual probe has a projection coefficient of variation of \(1.01\%\), and its actual loss decrease per state ranges from \(1.06\times10^{-4}\) to \(1.18\times10^{-4}\).

\paragraph{How much does Muon allocate to the frozen direction?}
Let \(D\) be the unit residual direction above. At each of the same 500 SGD states, we compute the full normalized SGD and exact Muon steps \(s\) at matched per-matrix RMS. For each proposal we record its signed length \(q=\langle s,D\rangle\) along \(D\) and evaluate \(L(W_t)-L(W_t+qD)\) on the full batch. We keep each method's own \(q\) when applying this component. Muon gives a larger \(q\) and a larger loss decrease at every state. Dividing Muon's means by SGD's gives \(38.31\) for signed length and \(37.12\) for loss decrease. Repeating the test at step 6000 with a separate direction fitted on states 5936--5999 gives \(40.80\) and \(39.90\), respectively.

\paragraph{How much does this one direction explain over a trajectory?}
From each checkpoint we run 500 updates with each optimizer and two more branches that exchange only the signed length along \(D\). At every state of an intervention branch we recompute both proposals there. We take the closest step to the receiving optimizer's proposal in Euclidean distance subject to matching the donor's \(q\) and retaining each matrix's original step norm. Thus the direction stays fixed while the assigned length adapts to each branch.

Starting from step 6628, giving SGD Muon's allocation lowers mean loss over the last 100 updates from \(0.067513\) to \(0.066195\). The reverse exchange raises Muon's mean from \(0.044108\) to \(0.045028\). Averaging the two effects and dividing by the loss gap between the original optimizers gives \(4.78\%\) of the tail gap. The same calculation at the final update gives \(2.65\%\). For the switch at step 6000, the corresponding shares are \(5.64\%\) and \(4.02\%\). A large gain along a single direction at common states can therefore account for a small share of the eventual gap. We next broaden the exchange to groups of parameter axes.

\subsection{Exchanging the Allocation on Pre-Switch Directions}
\label{app:allocation-exchange}
We switch at steps 6000 and 6628 of the same normalized SGD trajectory. Each basis uses only the preceding 64 full-batch gradients. For each weight matrix we retain its normalized residual direction from the estimator above and form candidate axes from the singular dyads of its mean gradient in descending singular-value order. We orthogonalize candidates against the accepted basis. A preliminary pass retains candidates with strictly positive descent projections on all fitting states after orientation by the mean. A second pass takes the same number of independent directions in spectral order without the sign filter, retaining the residual direction. We partition this second basis by its fitting signs. The two windows give 157 and 241 axes with constant sign and 517 and 425 axes with sign changes, respectively. These labels are frozen at the switch.

For a subset \(A\) of the basis (neither group, either group, or both), split the update into its projection \(U_A\) and remainder \(U_\perp\). At fixed layer inputs, their contributions to the output change are \(-\eta U_AX\) and \(-\eta U_\perp X\). By \eqref{eq:axisdecrease}, their signed contributions add on every output axis, \(D_h(U)=D_h(U_A)+D_h(U_\perp)\).

We replace the SGD projection on \(A\) with Muon's projection from the same gradient and rescale the SGD remainder to preserve the original matrix RMS. We also perform the reverse exchange, recomputing both proposals at each branch's own state. Let \(v(A)\) be the average of the loss improvement from giving SGD the Muon allocation on \(A\) and the loss penalty from giving Muon the SGD allocation on \(A\), divided by the natural SGD--Muon loss gap. Loss here is the mean over the last 100 of 500 updates. With \(P\) and \(F\) the previously same-sign and sign-changing groups, the union explains \(66.62\%\) and \(66.04\%\) at the two switches. Averaging the marginal effect of each group over both orders of addition attributes \(8.26\) and \(9.54\) percentage points to \(P\), and \(58.36\) and \(56.51\) to \(F\).

On the same SGD states, adjacent SGD proposals on the sign-changing group canceled more than \(99.7\%\) of their combined length. For Muon proposals on those states the fractions were \(11.5\%\) and \(13.8\%\) in the two windows. On the previously same-sign group, executing only Muon's allocated component lowered loss more than executing SGD's component at every one of the 500 common states in each window.

How much of the advantage survives averaging away the motion between successive predictions? For squared loss, the mean loss of two predictions equals the loss of their midpoint plus their variance around it. We paired consecutive predictions over updates 401--500 in each continuation. At switches 6000 and 6628, Muon's mean loss advantages over normalized SGD were \(0.02423\) and \(0.02341\). Computing loss at the prediction midpoints preserved \(79.0\%\) and \(78.7\%\) of those advantages. The two-step swings therefore explain only about one fifth of the gap. This comparison measures what survives two-step averaging across all outputs. The frozen-direction probe separately identifies a parameter movement that lowers actual loss at the tested states.

\subsection{How Much Descent Remains Along the Same Direction?}
\label{app:selection-ray}

\paragraph{Independent replications.}
On a constant slope, traveling farther leaves the same gain from another step. DSS suggests testing whether the measurable gain along a direction declines with prior use in a deep network. We used seed 42 to develop the probes. We then fixed the comparisons and generated four new problems with seeds \(s=43,44,45,46\). In FP64 we draw 64 independent \(32\times32\) initial matrices with entries from \(\mathcal N(0,1/32)\), 2,048 standard Gaussian input vectors and a Gaussian teacher matrix with the same entry variance as the initial matrices (PyTorch seeds \(s,s+1000,s+2000\), respectively). We multiply all but the leading teacher singular value by \(0.1\) and restore the original Frobenius norm. The loss is the mean squared error over all samples and output coordinates. We use full batches, no momentum and a step of RMS \(5\times10^{-5}\) for every matrix. Each seed supplies multiple related branches. All counts below exclude seed 42.

\paragraph{Holding the direction fixed.}
At each SGD switch (6,000 and 6,628) we fit \(D\) once from the preceding 64 gradients. All eight directions lower loss at each of the next 500 SGD states when probed and discarded. From each switch we run the same four branches as in the single-component exchange above. For each background rule we compare taking SGD's signed length along \(D\) with taking Muon's. Both lengths are recomputed at the branch's current weights. Matching layer norms requires a compensating change in the remaining components.

At each state after updates 451 through 500, we try \(W+rD\) and return to \(W\). We take the largest measured decrease over zero and the 49 radii \(r=0.0128\,2^{-j/4}\), \(j=0,\ldots,48\). The maximum radius uses the original per-layer budget in all 64 matrices. We average the 50 maxima within each branch. Figure~\ref{fig:selection}a compares these averages. In all 16 pairs the branch taking Muon's allocation travels farther along \(D\) and has a smaller mean downhill slope and smaller remaining gain. The median ratio of net projections is \(2.81\). The relative reduction in remaining gain ranges from \(3.8\%\) to \(94.8\%\). Its median across the four comparisons in each seed is \(75.5\%,73.4\%,73.7\%,60.6\%\), respectively.

The full-radius comparison agrees in 15 of 16 pairs. At step 6,628 of seed 45 with Muon as background, the full step overshoots on both branches. The mean decreases are \(-177.54\) and \(-144.59\) in millionths of loss for SGD and Muon allocations, respectively. The grid maxima average \(1.61\) and \(0.70\) in the same units. A bend in the path or a change in curvature can also reduce the gain along the original ray.

\paragraph{What if we fit a fresh direction?}
From SGD step 6,000 we continue with SGD, Muon or Fast YHO (frozen metric, \(\epsilon=.005\)). At each snapshot we first run 64 normalized SGD steps to fit a new residual direction and probe it at the next 500 SGD states. The SGD history has the largest mean full-radius decrease in zero of four seeds after 250 updates and all four after 1,000 and 2,000 updates. We also sought snapshots at losses \(.060,.057,.054\), choosing the nearest within \(0.0002\) of each target after at least 64 updates. We search up to 12,000 further SGD steps or 2,000 Muon or Fast YHO steps. Only three of twelve seed and target combinations admit all three histories. In all three the SGD history has the smallest decrease. The prediction of a consistent ranking across matched steps and matched loss fails. Refitting changes both the history and the direction. The consistent ordering in Figure~\ref{fig:selection}a concerns the same frozen direction.

\subsection{Redistributing Descent at Matched Gradient Inner Products}
\label{app:matched-descent}

\paragraph{Five starts per seed.}
We use the SGD and Muon states at step 6,000 and the three states obtained by continuing SGD from 6,000 for 2,000 steps with SGD, Muon or Fast YHO. From each start, both branches use the same layerwise \(\Sigma\) from Section~\ref{sec:signed}, normalized to unit Frobenius norm and frozen at that start with \(\epsilon=.005\). The signal scale is zero. The branches share a constraint computed from both current gradients. This coupling lets us vary the distribution of descent at a controlled total.

\paragraph{Constructing two allocations.}
For each layer let \(F=\Sigma^{-1/2}\) and take the SVD \(GF=\sum_i s_i u_i v_i^\top\) in decreasing order, retaining \(s_i>32\varepsilon_{\rm mach}s_1\). Write \(d_i=\|Fv_i\|_2\). The matrices \(B_i=u_i(Fv_i)^\top/d_i\) are Frobenius orthonormal. The Fast direction on this support has unit coefficient vector proportional to \((d_i)_i\). The second allocation multiplies the last \(\lceil r/2\rceil\) coefficients by \(1/4\) before renormalizing, where \(r\) is the retained rank.

On each step and layer, compute the inner product of each branch's gradient with its own unit Fast direction. Take the smaller as the common target. For a candidate above target, move along the normalized positive combination of the candidate and the unit Fast direction restricted to the last \(\lceil r/4\rceil\) modes. If the latter has inner product at least as large as the target, use the \(B_i\) with smallest gradient inner product instead. For a candidate below target move toward the unit gradient. Solve for the nonnegative mixing coefficient that reaches the target after normalization. Multiply the resulting unit direction by \(0.0016\) and subtract it from the weights. Calibration can change several shares at once.

\paragraph{Checking the floor at common states.}
For each start we also advance a separate SGD trajectory and test both proposals at each of 500 common states, discarding both proposals. We evaluate \(Z_{\mathrm{YH}}\) on the retained support by the least generalized eigenvalue of \(\sym(UG^\top)\) relative to \(T_0\). The first allocation has the higher floor in all 640,000 layer comparisons. The median ratio of the two mean scores over the 20 starts is \(3.99\). From each of the eight SGD starts the absolute difference between mean single-step losses is below \(1.11\times10^{-10}\). At all 6,000 states on the other twelve trajectories, the higher floor gives a higher immediate loss. These measurements compare proposals at fixed \(G\) and template. We use stronger and weaker protection to label the rules by this comparison. In the sustained intervention, the two gradients evolve separately.

\paragraph{From equal first-order decrease to different losses.}
Let \(s_t\) be the full applied parameter change and \(R_t=L(W_t+s_t)-L(W_t)-\langle \nabla L(W_t),s_t\rangle\). Starting from common weights, the cumulative difference in the linear terms vanishes under exact matching. The actual loss gap is then the sum of differences in \(R_t\), evaluated along the two evolving trajectories. We check actual changes from consecutive weights. Through 1,000 updates the maximum relative errors in layer RMS and gradient inner products are \(2.80\times10^{-14}\) and \(1.58\times10^{-11}\) or less. The absolute cumulative difference in linear terms is below \(2.80\times10^{-16}\) at the endpoint. We verified the losses at 500 and 1,000 updates on the full uncompressed batch.

\begin{table}[htbp]
\centering
\caption{Matched inner products. Each entry gives mean loss with stronger protection minus mean loss with weaker protection, in millionths of loss. Negative entries favor stronger protection. A star marks a switch from SGD at step 6,000.}
\label{tab:matched-descent}
\begin{tabular}{@{}lrrrr@{}}
\toprule
Start & 43 & 44 & 45 & 46\\
\midrule
\multicolumn{5}{c}{Primary window, updates 451 to 500}\\
SGD 6000 & \(-307.2\) & \(-66.1\) & \(-411.4\) & \(-178.7\)\\
SGD 8000 & \(-398.6\) & \(-199.3\) & \(-426.2\) & \(-405.3\)\\
Muon 6000 & \(-22.5\) & \(-16.3\) & \(-7.5\) & \(+3.0\)\\
Muon\(^*\) 8000 & \(-12.7\) & \(+4.7\) & \(+56.1\) & \(-8.0\)\\
Fast YHO\(^*\) 8000 & \(+5.8\) & \(-69.6\) & \(-29.2\) & \(-25.8\)\\
\midrule
\multicolumn{5}{c}{Exploratory extension, updates 951 to 1,000}\\
SGD 6000 & \(-1695.5\) & \(-1958.9\) & \(-2702.8\) & \(-1544.9\)\\
SGD 8000 & \(-1210.3\) & \(-2387.0\) & \(-2325.5\) & \(-1451.0\)\\
Muon 6000 & \(-29.0\) & \(-21.4\) & \(-35.0\) & \(-13.4\)\\
Muon\(^*\) 8000 & \(-51.2\) & \(+100.0\) & \(-41.8\) & \(+63.3\)\\
Fast YHO\(^*\) 8000 & \(-30.8\) & \(-15.7\) & \(-68.4\) & \(-33.0\)\\
\bottomrule
\end{tabular}
\end{table}

\paragraph{Windows and controls.}
In the primary window each seed favors stronger protection in four of five pairs (Table~\ref{tab:matched-descent}). After inspecting the first results we extended every pair, reproducing the first 500 updates. Stronger protection leads in 18 of 20 pairs over the last 50 steps, 17 over the last 500 and 15 at the final step. Figure~\ref{fig:selection}b plots the difference in 50-step mean losses divided by the weaker rule's mean loss, with positive values favoring stronger protection. We average percentages across pairs. In the extension's last window the eight SGD starts show reductions of \(5.42\%\) to \(10.59\%\), averaging \(7.73\%\). The other twelve average \(0.55\%\).

For a separate control we match the larger of the two Fast cosines with the respective gradients at every layer and step. Different gradient norms now allow different total first-order decreases. The rule with stronger protection gives lower mean loss over updates 451 to 500 in 7 of 20 pairs, even though it yields greater net displacement in 19. Matching just the first step and then running SGD gives 8 of 20. No seed meets the joint criterion of four wins in five starts under both sustained controls.

\subsection{Finding Persistent Descent Directly in Layer Outputs}
\label{app:output-probes}

\textbf{What can the layer's output gradients tell us on their own?}
For each layer we select a feature axis \(h\) and a signed sample profile \(q\) from its output gradients alone. The weight probe in Appendix~\ref{app:hidden-direction} plays no role in this search. We reuse five full-batch normalized SGD trajectories (seeds 42--46). Our initial windows start at steps 6,628 and 8,000. We subsequently add a disjoint window at 10,000 as a temporal check on the same seeds. Each fit uses only the 64 states immediately preceding its window. Layers, windows and consecutive states within a seed are dependent.

Write \(A_s=\partial L/\partial Y_s\in\mathbb R^{32\times 2048}\) for the gradient of the mean training loss with respect to a layer's sample outputs. Let \(\bar A\) be its fitting mean and \(P_k\) the orthogonal projector away from the top \(k\) eigenvectors of
\[
 \sum_s (A_s-\bar A)(A_s-\bar A)^\top.
\]
Freeze the leading left and right singular vectors \(h,q\) of \(-P_k\bar A\). The entries of \(q\) specify relative signed displacements along \(h\). We use \(k=2\) throughout the main test. Computations use a fixed orthonormal basis for the row space of the network inputs along the sample dimension.

\textbf{Direct intervention.}
At each of the next 500 original SGD states, change only this layer's output by \(a hq^\top\), propagate through the remaining layers and restore the state. We set the scale once from the fitting inputs. With \(\bar X\) their mean, \(R=32(5\times10^{-5})\) and \(v=R\bar X q/\|\bar Xq\|_2\), take \(a=\|\bar X^\top v\|_2\). This fixes the perturbation size even as the inputs change. If \(B_t\) is the product of downstream matrices, the exact loss decrease for our mean squared error is
\[
 -a h^\top A_t q-\frac{a^2\|B_t h\|_2^2}{32N},\qquad N=2048.
\]
A layer passes within a window only if both the linear term and the actual decrease are positive in all 500 trials. We count the 63 hidden layers, excluding the final readout. In the original ten windows the counts for \(k=0,1,2,4,8,16,24\) were respectively \(363,630,630,630,630,629,617\) out of 630. Thus even one removed mode sufficed here. The table separates the later check. We count each layer once per seed and window.

\textbf{How much of an optimizer step follows the frozen direction?}
At each common SGD state, form both momentum-free weight proposals with identical matrix RMS \(5\times10^{-5}\). Holding the current layer inputs fixed, let \(d=h^\top\Delta W X\). The signed step along the perturbation is \(d q\), whereas the predicted decrease on the entire axis is \(-h^\top A_t d^\top=\eta D_h(U)\) by \eqref{eq:axisdecrease}. The former tests the frozen profile, the latter uses all samples' current slopes. We average each quantity over all hidden layers and states in each row before dividing the Muon mean by the normalized SGD mean.

\begin{center}
\begin{tabular}{lrrrr}
\toprule
Window start & Passed / tested & Signed step & \(\|d\|_2\) & Predicted decrease on \(h\)\\
\midrule
6,628 & 315/315 & \(16.71\times\) & \(5.53\times\) & \(3.82\times\)\\
8,000 & 315/315 & \(15.62\times\) & \(7.87\times\) & \(6.87\times\)\\
10,000 (later check) & 315/315 & \(17.43\times\) & \(7.55\times\) & \(3.68\times\)\\
\midrule
All & 945/945 & \(16.51\times\) & \(6.84\times\) & \(4.47\times\)\\
\bottomrule
\end{tabular}
\end{center}

Both signed quantities have positive means for each optimizer, and both ratios exceed one in each of the 15 seed and window combinations. The archived Muon implementation uses all columns of the square SVD, including numerical completions of nearly null directions. Keeping only singular values above \(32\) times machine precision times the largest singular value and restoring the same RMS gives pooled ratios \(21.48\) and \(5.82\) for signed step and predicted decrease, respectively.

\textbf{Can fixed weights reproduce the perturbations?}
A fixed update \(hv^\top\) produces sample profile \(X_t^\top v\), which changes over time. We apply the updates jointly to all 64 matrices at the original RMS and recompute the full network separately at each state. Using \(v\) from the scale calibration above, the joint update passes the same first-order and actual decrease tests throughout only 2 of the initial 10 windows and none of the 5 later windows.

After inspecting the first six windows we also fitted \(v\) by minimizing \(\sum_s\|X_s^\top v-q\|_2^2\) over the same 64 fitting states, using a relative singular-value cutoff of the square root of machine precision, then rescaling to length \(R\). This exploratory update passes in all 10 original and all 5 later windows. Its mean hidden-layer profile cosine with \(q\) is only \(0.207\). Thus a fixed weight update can retain descent without closely reproducing the prescribed sample motions.

\section{Turning Paths, Continuations and Training Protocols}
\label{app:continuation-readouts}

\subsection{Following a Turning Valley}
\label{sec:turning-valley}
\begin{figure}[!htbp]
\centering
\includegraphics[width=\linewidth]{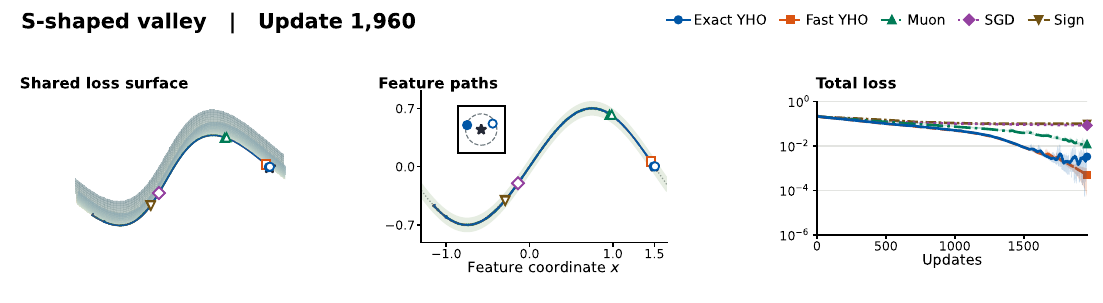}
\caption{Five update rules on the same S-shaped valley. All panels end at update 1,960, the first time either YHO variant places both samples in the target disk. Color and shape identify the update rule. Filled and open markers locate its two samples. The inset magnifies the target disk around the star. Faint traces show total loss and bold traces its trailing mean over up to 21 updates. Each rule uses its own gradient moving average, initialized at zero. Sign takes its elementwise sign.}
\label{fig:s-valley-arrival}
\end{figure}

Figure~\ref{fig:s-valley-arrival} follows both samples through the S-shaped valley with correlated inputs. The local downhill tangent rotates as the valley turns, while crossing its walls incurs a steep loss penalty. Each column of \(WX\) gives one sample's position \((x,y)\), with loss \(40[y-0.7\sin(\pi x/1.5)]^2+0.015(x-1.5)^2\). Both samples can reach the unique feature minimum \((1.5,0)\) under one shared weight matrix. We use \(X=\bigl(\begin{smallmatrix}2&-1\\-1&2\end{smallmatrix}\bigr)/\sqrt5\), whose input second moment has condition number nine. All methods start at the same two feature positions, approximately \((-1.136,-0.456)\) and \((-1.012,-0.609)\), taken from a Muon two-cycle with identity inputs. Each parameter update has RMS \(0.003125\), and both YHO variants use \(\epsilon=0\).

All five rules use gradient momentum \(0.9\). We count arrival when both samples lie within Euclidean distance \(0.01\) of the minimum at the same update. Exact YHO first reaches this neighborhood at update 1,960. At that update, Muon's two samples have rounded the bend (mean \(x=0.974\)), while SGD's samples are still approaching it (mean \(x=-0.138\)). Fast YHO reaches the target neighborhood at update 1,995 and Muon at update 2,546.

\subsection{Deep-Chain Training from Initialization}
\label{app:chain-from-initialization}

We train a width-32, 64-layer linear network on 2,048 fixed samples from a near-rank-one teacher. Its squared loss is nonconvex in the 65,536 jointly trained weights. Each matrix takes a Frobenius step of \(1.6\times10^{-3}\). The Adam comparator uses bias-corrected moments with coefficients \((0.9,0.999)\) \citep{kingma2014adam}, then normalizes its direction and orients it for nonnegative alignment with the current gradient. Muon uses the current full-batch gradient.

\begin{table}[htbp]
\centering
\caption{Deterministic 64-layer chain from initialization. The first column of losses is measured after one weight update. The tail is the mean of the last 500 recorded losses in the 8,500-step run.}
\label{tab:reversal}
\begin{tabular}{lrr}
\toprule
Direction & After one update & Tail loss \\
\midrule
SGD  & \textbf{0.958195} & 0.065143 \\
Adam & 0.960269 & 0.031765 \\
Muon & 0.969514 & \textbf{0.004013} \\
\bottomrule
\end{tabular}
\end{table}

SGD and Adam lead after the first two updates. On the trailing 50-step mean, Muon overtakes them at steps 952 and 1,179, respectively, and stays ahead through the recorded run (Table~\ref{tab:reversal} and Figure~\ref{fig:trajectories}). The data are fixed, and Muon has no momentum. Section~\ref{sec:deep-chain} probes sustained descent on the ensuing SGD plateau.

\input{trajectory_figure.tex}

\subsection{Recovering Descent from SGD and Muon Plateaus}
\label{sec:chain-continuations}

We save one checkpoint after 6,000 updates of normalized SGD and one after 6,000 updates of exact Muon. In the initial sweeps, all branches from a given checkpoint run 2,000 more updates on the same full batch. We hold the learning-rate multiplier fixed at \(5\times10^{-5}\), with no schedule, and match the applied update RMS at \(5\times10^{-5}\). For the width-32 matrices this is a Frobenius step length of \(1.6\times10^{-3}\). All branches and both checkpoint histories use zero momentum.

The SGD checkpoint starts at loss \(0.06716333\). Its two preceding 500-update windows differ by 1.32\% in mean loss. From that checkpoint we continue SGD, switch to Muon, or switch to Fast YHO. From the Muon checkpoint, which starts at \(0.00702866\), we continue Muon or switch to the same update. At both checkpoints, the Fast YHO branches use the same eight values of \(\epsilon\) from \(0.025\) down to \(10^{-4}\) in Table~\ref{tab:continuation}. The input metric \(\Sigma_{x,\epsilon}\) is estimated from the inputs at the shared checkpoint and held fixed throughout the branch. The update is proportional to the polar factor of \(G\Sigma_{x,\epsilon}^{-1/2}\) followed by right multiplication by \(\Sigma_{x,\epsilon}^{-1/2}\). The continuation directions use the complete SVD frame throughout, matching the frame convention of the Muon control. At numerical rank deficiency this convention includes directions beyond the numerical support and can differ from the support-only limit in Theorem~\ref{thm:signed}.

\begin{figure}[!htbp]
\centering
\includegraphics[width=\linewidth]{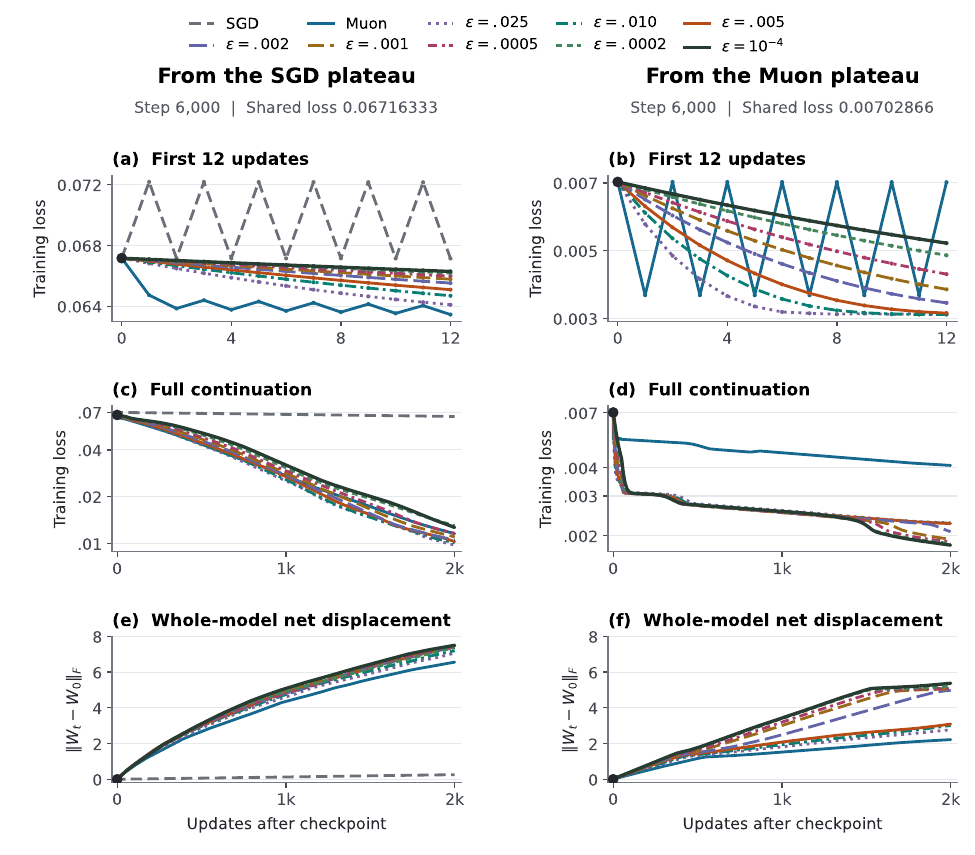}
\caption{Matched-budget continuations from the SGD plateau (left) and the Muon plateau (right). Each column branches from its own shared step-6000 checkpoint. Black dots mark the common state at update 0. The top row shows the raw losses over the first 12 updates. The middle row uses trailing means of up to 50 loss readings on logarithmic loss axes. The bottom row shows the Frobenius norm of the full parameter change from the shared checkpoint, through all 2,000 updates. Every branch uses the same fixed learning rate and applied update RMS of \(5\times10^{-5}\), with no momentum. The curves labeled by \(\epsilon\) use the update derived from \(Z_{\mathrm{YH}}\), with the same values in both columns.}
\label{fig:plateau-continuations}
\end{figure}

\begin{table}[htbp]
\centering
\caption{Continuation from each shared checkpoint in the deterministic chain. Tail loss averages the final 500 recorded loss values. Net displacement covers all 2,000 updates.}
\label{tab:continuation}
\begin{tabular}{lrrrr}
\toprule
& \multicolumn{2}{c}{From SGD} & \multicolumn{2}{c}{From Muon} \\
\cmidrule(lr){2-3}\cmidrule(lr){4-5}
Continuation & Tail loss & Net displacement & Tail loss & Net displacement \\
\midrule
SGD & 0.06612050 & 0.25760 & \multicolumn{2}{c}{\(\cdot\)} \\
Muon & 0.01375046 & 6.55966 & 0.00420009 & 2.22038 \\
\midrule
Fast YHO, \(\epsilon=.025\) & \textbf{0.01176494} & 7.06978 & 0.00232513 & 2.77321 \\
Fast YHO, \(\epsilon=.010\) & 0.01188206 & 7.20234 & 0.00231561 & 3.01686 \\
Fast YHO, \(\epsilon=.005\) & 0.01214273 & 7.46258 & 0.00231394 & 3.09303 \\
Fast YHO, \(\epsilon=.002\) & 0.01223038 & 7.41050 & 0.00226504 & 4.98128 \\
Fast YHO, \(\epsilon=.001\) & 0.01300219 & 7.41439 & 0.00209707 & 5.05052 \\
Fast YHO, \(\epsilon=.0005\) & 0.01394352 & 7.40739 & 0.00201703 & 5.10263 \\
Fast YHO, \(\epsilon=.0002\) & 0.01564187 & 7.36532 & 0.00195509 & 5.20165 \\
Fast YHO, \(\epsilon=10^{-4}\) & 0.01587105 & \textbf{7.50251}
                           & \textbf{0.00193478} & \textbf{5.37576} \\
\bottomrule
\end{tabular}
\end{table}

\begin{samepage}
After the SGD checkpoint, Muon lowers loss more on the first update than the \(\epsilon=.005\) branch does. From update 857 onward, that branch has lower trailing-50 loss through the end of the run. Across all SGD branches shown, \(\epsilon=.025\) gives the lowest tail loss, 14.4\% below switching to Muon, and increases whole-model net displacement by 7.8\%. The \(\epsilon=10^{-4}\) branch gives the largest net displacement, 14.4\% above Muon, and has a tail loss 15.4\% above Muon.
\par
\end{samepage}

From the Muon checkpoint, the \(\epsilon=10^{-4}\) branch lowers mean tail loss by \(53.9\%\) and increases whole-model net displacement by \(142.1\%\) relative to continued Muon. Over the sweep in Table~\ref{tab:continuation}, giving the observed input second moment more weight lowers tail loss and increases net displacement. The raw loss and short-window displacements also show reduced cancellation after the switch (Appendix~\ref{app:continuation-readouts}). Equation~\eqref{eq:featuremotion} gives the corresponding feature-space measurement on a fixed probe set.

\subsection{TinyGPT Training from Initialization}
\label{sec:transformer-check}

TinyGPT tests the positive-\(\delta\), SVD-free update in \eqref{eq:fast-update} from initialization. On the L24 nanoGPT-style decoder \citep{karpathy2022nanogpt} (width 256, four attention heads), both arms train at the character level on TinyShakespeare \citep{karpathy2015tinyshakespeare}. They use the same deterministic batches, hidden-matrix routing, an applied update RMS of \(5\times10^{-4}\), and AdamW for the remaining parameters \citep{loshchilov2017decoupled}. Fast YHO estimates the input second moment with an EMA of decay 0.98 and uses the optimizer's momentum as the matrix signal.

The best setting in the grid, \((\epsilon,\delta_{\rm run})=(.65,.020)\), reaches \(0.254669\) over the last 500 of 5,000 updates. The archived BF16 Muon control reaches \(0.272898\), giving Fast YHO a \(6.7\%\) lower tail loss.

\subsection{Qwen2 Checkpoint Selection and Sweep}
\label{app:qwen-sweep}

We train a randomly initialized Qwen2 decoder with 22 layers and width 2,048 \citep{yang2024qwen2} for 5,000 updates using Muon. We use Hugging Face Transformers \citep{wolf2020transformers} and OpenWebText-100K \citep{gokaslan2019openwebtext,elriggsowt100k}, with batches of eight 512-token sequences on H100 NVL GPUs. Every 25 updates, we measure loss on the same eight sequences from the training set. The detector saves a checkpoint when the absolute relative change between two consecutive windows of eight readings first reaches \(0.5\%\) or less. It rearms when the change exceeds the threshold. This yields seven checkpoints on one Muon trajectory.

From each Qwen2 checkpoint, we continue Muon and run Fast YHO for 2,000 updates. The two arms use the same batches, hidden-matrix update RMS of \(5\times10^{-4}\), zero hidden-matrix momentum, and the same auxiliary optimizer settings (learning rate \(10^{-3}\), second-moment decay \(0.95\)). Both use Muon's five-step BF16 Newton--Schulz polynomial \citep{jordan2024muon}. Fast YHO freezes the input second moments at the shared checkpoint and applies \eqref{eq:fast-update}.

\begin{figure}[!htbp]
\centering
\includegraphics[width=.69\linewidth]{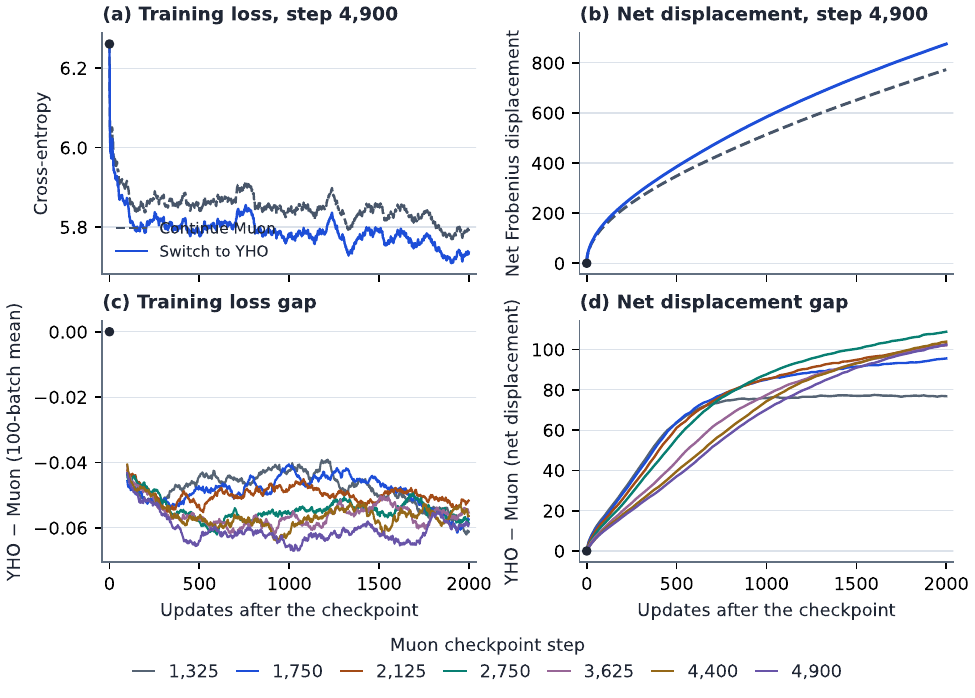}
\caption{Paired training loss and hidden-weight net displacement in continuations from step 4,900 (a,b), with gaps across all seven checkpoints (c,d). Loss is averaged over up to 100 batches.}
\label{fig:qwen-plateau}
\end{figure}

We test \(\epsilon\in\{.001,.002,.005,.010,.025\}\), reusing the archived Muon controls and the original \(\epsilon=.005\) branches. We select a common setting by the mean paired difference in the last 500 batches of training loss across the seven checkpoints. The selected \(\epsilon=.025\) also gives the lowest tail loss at each checkpoint (Table~\ref{tab:qwen-plateau}). It gives lower training loss than Muon in every complete 100-batch paired window (Figure~\ref{fig:qwen-plateau}).

\begin{table}[!htbp]
\centering\small
\caption{Seven checkpoints on one Qwen2 trajectory. We report final 500-step mean losses and the ratio of Fast YHO to Muon net displacement (\(\epsilon=.025\) for Fast YHO).}
\label{tab:qwen-plateau}
\setlength{\tabcolsep}{3.8pt}
\begin{tabular}{rrrr}
\toprule
Step & Muon & Fast YHO & Ratio \\
\midrule
1,325 & 5.9734 & 5.9183 & \(1.078\) \\
1,750 & 5.9538 & 5.8997 & \(1.104\) \\
2,125 & 5.9461 & 5.8956 & \(1.116\) \\
2,750 & 5.9308 & 5.8760 & \(1.130\) \\
3,625 & 5.8720 & 5.8161 & \(1.127\) \\
4,400 & 5.8435 & 5.7871 & \(1.133\) \\
4,900 & 5.8102 & 5.7496 & \(1.133\) \\
\bottomrule
\end{tabular}
\end{table}

In the original \(\epsilon=.005\) timing comparison, excluding the one YHO run that shared a GPU with another job, Fast YHO took \(1.25\)--\(1.26\times\) as long per training step as Muon on H100 NVL GPUs across the six remaining Qwen2 pairs (means over 2,000 updates, excluding setup and periodic diagnostics).

\subsection{Additional Chain and Qwen2 Readouts}
\label{app:chain-readouts}

\begin{figure}[!htbp]\centering
\includegraphics[width=.48\linewidth]{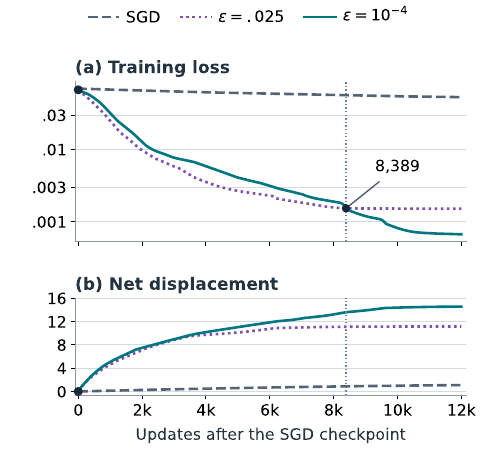}
\caption{Trailing 50-step training loss and net parameter displacement at matched RMS. From the same SGD checkpoint, the \(\epsilon=10^{-4}\) branch moves farther first and takes the loss lead at update 8,389.}
\label{fig:sgd-long-crossover}
\end{figure}

\paragraph{Measuring cancellation across steps.}
For concatenated weight increments \(d_t\), the endpoints give
\[
 \Big\|\sum_t d_t\Big\|_2^2
 =\sum_t\|d_t\|_2^2+2\sum_{i<j}d_i^\top d_j .
\]
Matching every step length fixes the first sum. A larger distance then measures greater net alignment across steps, even when the persistent directions turn. One can measure it from two weight snapshots without estimating the CS or PS. For a single matrix with net change \(A\), the same squared distance equals \(\mathbb E\|Ax\|_2^2\) on probes with \(\mathbb E[xx^\top]=I\). Real inputs weight this motion differently.

We checked the 63 hidden matrices over the 15 paired 500-step windows in Appendix~\ref{app:output-probes}. Normalized SGD retained \(0.82\%\) of its path length as net displacement and Muon retained \(42.56\%\) on average. Splitting each window into four consecutive blocks of 125 steps, the mean cosine between adjacent net updates was \(0.023\) and \(0.577\), respectively. Muon had the higher cosine in all 45 paired comparisons. On the actual inputs at each fork, the direct output change \((\sum_\ell\|A_\ell X_{\ell,0}\|_F^2/N)^{1/2}\) was also larger for Muon in all 15 pairs (\(1.099\) versus \(0.072\) on average). These measurements describe motion. Its effect on loss depends on where the steps lead.

\paragraph{Long continuations.}
In the continuation from the Muon checkpoint, unsmoothed loss gives a separate view of the alternating component. Splitting the last 500 loss readings by step parity, the absolute gap between the two means is \(2.88\times10^{-3}\) under continued Muon and \(1.56\times10^{-6}\) at \(\epsilon=10^{-4}\). In the last 100 overlapping 50-step windows, the mean fraction of path length retained as net displacement in concatenated parameter space rises from \(0.121\) to \(0.345\). These retrospective readouts support reduced cancellation together with greater net progress. The feature trajectories in Figure~\ref{fig:stiff} resolve transverse and longitudinal motion directly.

Why can the branch that moves farther initially have higher loss? Its motion across the valley subsides more slowly. We identify the initial transverse axis from the alternating component of the first two output changes under continued SGD. Over the first 12 updates at \(\epsilon=10^{-4}\), the magnitude of the residual on this axis falls almost linearly: each step removes \(1.04\) to \(1.05\) percentage points of its starting magnitude. At update 12 it retains \(87.4\%\) of that magnitude, compared with \(41.0\%\) at \(\epsilon=.025\). The difference in squared residual on this axis accounts for \(88.0\%\) of the loss gap at that update. By update 2,000 its contribution to loss is below \(10^{-8}\) in both branches.

At update 2,000, the \(\epsilon=10^{-4}\) and \(\epsilon=.025\) branches had trailing-500 means of \(0.01587105\) and \(0.01176494\). At the crossover, their net displacements were \(13.60\) and \(11.12\), and grew by another \(0.96\) and \(0.02\) by update 12,000. Over the last 500 updates, their mean losses were \(0.00067027\) and \(0.00151161\). Continued SGD at the same horizon gave \(0.05330464\) and net displacement \(1.10\). For comparison, the distance between the network's predictions and its checkpoint predictions on the fixed training set takes the sustained lead only at update 8,860, after the loss crossover.

We continued the \(\epsilon=.001\) and \(\epsilon=.025\) branches from the same step-4,900 Muon checkpoint on L20 GPUs. We retained the batch order, update RMS, zero momentum, and frozen input factors. At step 16,900 the \(\epsilon=.001\) branch had already moved \(13.7\%\) farther than \(\epsilon=.025\) from the common checkpoint (\(2712\) versus \(2385\)), yet its trailing 500-batch training loss was still higher (\(5.58374\) versus \(5.56532\)). The loss ordering first reversed at step 22,122 and held from step 22,149 through step 28,900 (Figure~\ref{fig:qwen-long}). The final means were \(5.44089\) and \(5.46353\), respectively. On this trajectory, the displacement lead preceded the sustained loss lead by at least 5,249 updates.

At step 16,900 we also forked the \(\epsilon=.001\) branch. Recomputing the input-metric factors \(L\) every 32 updates using the current model on the same eight fixed training sequences lowered the final 500-batch mean by a further \(0.01591\), to \(5.42498\). Displacement from this second fork increased from \(2268\) to \(2515\). All three continuations processed the same 12,000 minibatches after the fork.

The matched Muon continuation processed the same 24,000 minibatches from the common checkpoint, with the same update RMS and zero momentum. Its final 500-step mean was \(5.63735\). Final net displacement from the common checkpoint was \(3343.20\) for Muon and \(3446.11\), \(3860.53\), and \(3883.99\) for frozen \(.025\), frozen \(.001\), and refreshed \(.001\), respectively.

Net displacement records distance without indicating whether loss fell. Across the five Qwen2 sweep settings, the mean tail-loss advantage grew from \(0.0311\) to \(0.0553\) as \(\epsilon\) increased, while the mean net displacement ratio fell from \(1.305\) to \(1.117\). For the selected setting, the median decrease over the seven checkpoints was \(0.055\).

\subsection{4B Training Protocol and Matched-Time Comparison}
\label{app:moonlight-4b-time}
Both methods use Nesterov momentum \(0.95\), decoupled weight decay \(0.1\) and direction RMS \(0.2\) before learning-rate scaling. Fast YHO uses an input moment EMA with decay \(0.98\) and a Cholesky refresh every 64 steps. After a 100-step warmup to \(0.001\), the learning rate follows a cosine schedule to zero at step 20,000. We resume both runs with optimizer states intact, raising the learning rate from zero to \(10^{-4}\) over 100 steps and holding it there.

For each update, we sample 16 sequences of 512 tokens uniformly with replacement from the 212,596 training sequences in OpenWebText-100K. We process them in microbatches of two. Sampling follows the global step index, so both runs continue with the same batches in the same order. Each checkpoint restores the model weights, momentum buffers and AdamW state. Fast YHO also retains its input moments, cached factors and position in the 64-step refresh cycle.

\begin{figure}[!htbp]
\centering
\includegraphics[width=.59\linewidth]{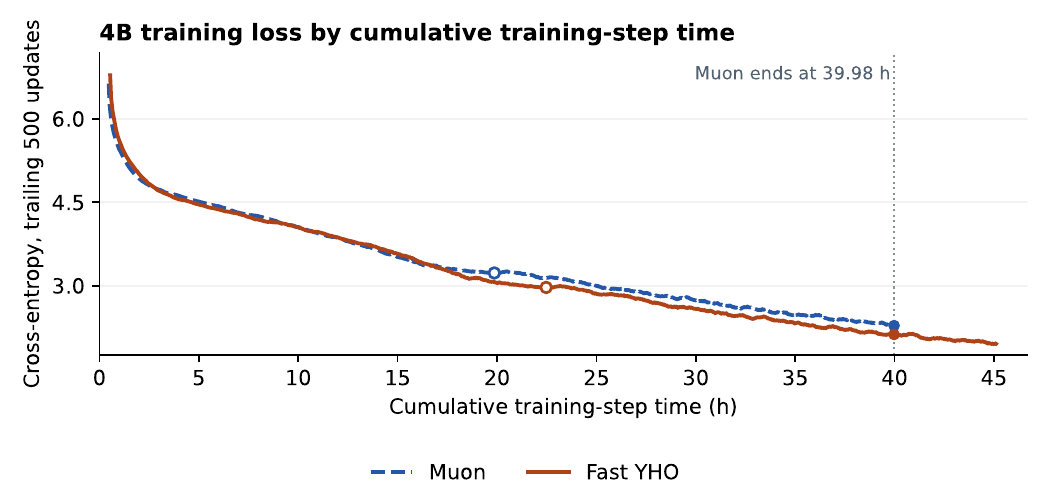}
\caption{Training cross-entropy on H100 NVL. Open circles mark the 20,000-step checkpoints. Filled circles compare both runs when Muon completes 40,000 updates at 39.98 hours. Fast YHO completes 40,000 updates at 45.11 hours.}
\label{fig:moonlight-4b-time-full}
\end{figure}

Figure~\ref{fig:moonlight-4b-time-full} sums training-step times across both stages, including data sampling, forward and backward passes, optimizer steps and factor refreshes. Initialization, checkpoint I/O, diagnostics between steps, the pause between stages and final evaluation are excluded. At each common time we use the last completed update in each run. The 500-step loss windows span the checkpoint boundary.

At Muon's first endpoint (19.87 hours), Fast YHO has completed 17,687 steps and leads by \(0.1628\) in training cross-entropy. At Muon's final endpoint (39.98 hours), Fast YHO has completed 35,484 steps and leads by \(0.1594\) (\(2.1243\) versus \(2.2837\)). Thus the advantage at equal training time is similar at the two endpoints even as the advantage at equal step count grows.

\subsection{Input Metric Permutation and Optimizer Switches in 4B Training}
\label{app:geometry-ablation}

All three branches of the permutation test start at the Muon checkpoint at step 20,000 with the same momentum buffers and auxiliary AdamW state. We reuse steps 20,001 through 25,000 of the Muon continuation in Appendix~\ref{app:moonlight-4b-time}. Both Fast YHO branches use the same batches, learning rates and update RMS as Muon. To initialize the input statistics absent from the Muon checkpoint, we replay the preceding 16 batches at fixed weights without parameter updates.

For each group of matrices sharing an input, we draw one permutation \(\Pi\) and keep it fixed throughout the shuffled run. At every refresh, Shuffled YHO replaces the factor \(L\) in Algorithm~\ref{alg:fast-yho} by \(\Pi L\). Since
\[
(\Pi L)(\Pi L)^\top=\Pi\Sigma^{-1}\Pi^\top=(\Pi\Sigma\Pi^\top)^{-1},
\]
the permutation preserves the spectrum of that branch's current metric while changing how it acts on the original input coordinates. The inputs and gradient coordinates stay in their original order. Both YHO branches use \(\epsilon=.025\), update their own input moments with decay \(0.98\) and refresh the factor every 64 updates starting at step 20,001. Their spectra can therefore diverge as training proceeds.

\begin{table}[!htbp]
\centering\small
\caption{4B continuations from the same Muon checkpoint. Loss averages steps 24,501 through 25,000. Net displacement covers the 217 hidden matrices since step 20,000.}
\label{tab:permute-absolute}
\begin{tabular}{@{}lrr@{}}
\toprule
Update rule & Loss & Net displacement \\
\midrule
Muon & 3.01311 & 450.60 \\
Fast YHO & \textbf{2.99807} & 464.61 \\
Shuffled YHO & 3.02451 & 454.97 \\
\bottomrule
\end{tabular}
\end{table}

Fast YHO leads both controls in all 4,501 overlapping 500-step windows (Figure~\ref{fig:geometry-ablation}). Over the prespecified final window (Table~\ref{tab:permute-absolute}), its training cross-entropy is \(0.02644\) below Shuffled YHO and \(0.01504\) below Muon. Its advantage over Shuffled YHO grows in all ten disjoint 500-step blocks from an initial \(0.00860\).

In both experiments we measure the joint Euclidean displacement of 217 hidden matrices from step 20,000 every 500 updates, including weight decay. Here RMS matching applies to the optimizer step before decay, so the distance also reflects shrinkage. We exclude AdamW's shared embedding and output weights, attention biases and RMSNorm gains. Relative to Muon, Fast YHO and Shuffled YHO move an extra \(14.0054\) and \(4.3702\), respectively. Shuffling removes \(68.8\%\) of this difference and retains \(4.3702/14.0054\approx31.2\%\) of the extra displacement.

At equal cumulative training-step time, when Muon finishes these 5,000 updates (4.98 hours), Fast YHO has completed 4,379 updates and has a higher trailing loss (\(3.0512\) versus \(3.0131\)). Fast YHO and Shuffled YHO complete the 5,000 updates in 5.70 and 6.39 hours, respectively.

\textbf{Branches and readouts for the bidirectional switch.}
Figure~\ref{fig:4b-switch} reuses both original continuations. The first 5,000 updates of the orange curve are the unpermuted Fast YHO branch above. At step 25,000 we restore its input moments, cached factors and refresh phase and continue to step 40,000, retaining the original displacement reference. The purple curve switches from Fast YHO to Muon at step 20,000, retaining only the optimizer state common to both methods. The trailing mean spans the checkpoint boundary. Step 20,500 ends the first window containing only updates after the switch.

Within each fork we subtract Muon's hidden-matrix distance from Fast YHO's at every observation. At step 40,000 the distances from the Muon checkpoint are \(1{,}029.19\) for Fast YHO and \(988.69\) for Muon. From the Fast YHO checkpoint they are \(963.73\) and \(952.04\), respectively. Across checkpoints we compare trailing training loss. Orange first falls below purple at step 38,327 and remains lower from step 38,330 through the end of the run.

\end{document}

%% file: yho_design_space.tex
\newcommand{\yhodesignspace}[2]{%
  \begin{tikzpicture}[
    x=1pt,y=1pt,font=\footnotesize,
    axis/.style={draw=black!70,line width=.45pt},
    endpoint/.style={font=\footnotesize\bfseries,text=muoncol,inner sep=1.5pt},
    ticklabel/.style={font=\scriptsize,text=black!75,inner sep=1.5pt}
  ]
    \fill[muoncol!5] (0,0) rectangle (132,40);
    \draw[axis,->] (0,0) -- (138,0);
    \draw[axis,->] (0,0) -- (0,47);
    \draw[epsmid,line width=1pt] (0,0) -- (0,32);
    \draw[epsmid,line width=.75pt,densely dotted] (0,32) -- (0,40);
    \fill[epsmid] (0,0) circle[radius=1.6pt];
    \draw[epsmid,line width=.7pt,fill=white] (0,40) circle[radius=1.6pt];
    \draw[axis] (132,0) -- (132,-2.5);
    \node[ticklabel,below] at (0,-2) {\(0\)};
    \node[ticklabel,below] at (132,-2) {\(1\)};
    \node[below] at (67,-3) {\(1-\epsilon\)};
    \node[left] at (0,20) {\(\delta\)};
    \node[ticklabel,left] at (0,40) {\(\infty\)};
    \node[endpoint,anchor=south west] at (4,1) {#1};
    \node[endpoint,anchor=west] at (4,40) {#2};
    \node[text=black!80] at (79,21) {YHO / Fast YHO};
  \end{tikzpicture}%
}

%% file: trajectory_figure.tex
\begin{figure}[!htbp]
\centering
\begin{tikzpicture}
\begin{axis}[
  width=.71\linewidth,height=4.7cm,grid=major,
  grid style={black!10},axis line style={black!45},
  tick align=outside,tick style={black!45},tick label style={font=\scriptsize},
  label style={font=\scriptsize},legend style={font=\scriptsize,draw=none},
  mark=none,semithick,scaled ticks=false,
  xlabel={Updates},ylabel={Training loss},ymode=log,
  xmin=0,xmax=8500,xtick={0,4000,8000},xticklabels={0,4k,8k},
  ytick={.004,.02,.1,1},yticklabels={.004,.02,.1,1},legend pos=north east]
  \addplot[epshigh,dashdotted] table[x=step,y=sgd,col sep=comma] {chain_from_initialization.csv};
  \addlegendentry{SGD}
  \addplot[epsmid,dashed] table[x=step,y=adam,col sep=comma] {chain_from_initialization.csv};
  \addlegendentry{Adam}
  \addplot[muoncol] table[x=step,y=muon,col sep=comma] {chain_from_initialization.csv};
  \addlegendentry{Muon}
\end{axis}
\end{tikzpicture}
\caption{Training loss from a common initialization in the deterministic 64-layer chain. Each curve shows the trailing mean of up to 50 loss readings.}
\label{fig:trajectories}
\end{figure}